\PassOptionsToPackage{table,HTML}{xcolor}

\documentclass[10pt]{article}

\usepackage[letterpaper,top=22.5mm,bottom=25mm,left=25mm,right=25mm]{geometry}
\usepackage{caption,natbib,xcolor}
\definecolor{ink}{HTML}{1C2B33}
\definecolor{sea}{HTML}{007C99}
\usepackage[colorlinks,linkcolor=sea,citecolor=sea,urlcolor=sea]{hyperref}
\setcitestyle{authoryear,round,semicolon,aysep={,}}
\makeatletter
\renewcommand\section{\@startsection{section}{1}{0pt}{-13pt}{5pt}{\Large\sffamily\bfseries\color{ink}}}
\renewcommand\subsection{\@startsection{subsection}{2}{0pt}{-10pt}{3pt}{\normalsize\sffamily\bfseries}}
\renewcommand\paragraph{\@startsection{paragraph}{4}{0pt}{-5pt}{-.5em}{\normalsize\sffamily\bfseries}}
\makeatother

\usepackage{fontspec}
\DeclareTextFontCommand{\textbf}{\bfseries\sffamily}
\usepackage{latexsym}

\usepackage{graphicx}
\usepackage{booktabs}
\usepackage{amsmath}
\usepackage{enumitem}
\usepackage{microtype}
\usepackage{tcolorbox,tikz}
\definecolor{obsrule}{HTML}{294C60}
\definecolor{obsbackground}{HTML}{E5EEF3}
\newtcolorbox{observation}[1]{
arc=0pt,outer arc=0pt,boxsep=0pt,
before skip=6pt,after skip=5pt,fontupper={\normalsize\hyphenpenalty=5000\emergencystretch=1em},
boxrule=0pt,left=3.5pt,right=3.5pt,colback=obsbackground,colframe=obsbackground,titlerule=0pt,
title={Observation~#1\enspace{\color{obsrule!62}\leaders\hrule height 3.45pt depth -3.05pt\hfill\kern0pt}},coltitle=obsrule,fonttitle=\normalsize\sffamily\bfseries,
bottom=6pt,top=4pt,colbacktitle=white,toptitle=1pt,bottomtitle=4pt,lefttitle=0pt,righttitle=0pt
}
\title{Looping Can Improve LLM Self-Assessment}

\begin{document}
\color{ink}
\begin{tcolorbox}[colback={rgb,255:red,239;green,246;blue,246},colframe=white,boxrule=0pt,arc=8pt,left=13pt,right=13pt,top=17pt,bottom=17pt]
\makeatletter
{\sffamily\bfseries\color{black}\fontsize{19.0}{20}\selectfont\raggedright\@title\par}
\makeatother
\vspace{8pt}
{\sffamily\bfseries\color{black}\fontsize{11}{13}\selectfont Shiyu Ni\textsuperscript{\rm{1,2,3}}\enspace
Minghao Tang \textsuperscript{\rm{1,2,3}}\enspace
Sunhao Dai \enspace
Jiafeng Guo\textsuperscript{\rm{1,2,3}}\enspace
Keping Bi\textsuperscript{\rm{1,2,3}}\par}
\vspace{8pt}
{\fontsize{10.5}{14}\selectfont
    \textsuperscript{\rm 1}State Key Laboratory of AI Safety\\
    \textsuperscript{\rm 2}Institute of Computing Technology, Chinese Academy of Sciences\\
    \textsuperscript{\rm 3}University of Chinese Academy of Sciences\par}
\vspace{7pt}
{\fontsize{11}{13.5}\selectfont Accurate self-assessment is essential for trustworthy large language models (LLMs), yet the models tend to be overconfident. While the extra computation involved in explicit reasoning can benefit self-assessment, the generated reasoning content may also interfere with it. Looped LLMs offer a way to increase reasoning computation without generating more intermediate tokens. However, how such computation affects self-assessment remains largely unexplored. We systematically investigate self-assessment in looped LLMs and compare the effects of increasing recurrent depth and explicit reasoning effort. Our experiments across six knowledge-intensive and reasoning-intensive benchmarks reveal four main findings. \textbf{(1)}~The looped LLM still remains overconfident, typically more so after answering. \textbf{(2)}~More recurrent computation improves accuracy and reduces confidence primarily in incorrect responses. This generally improves confidence calibration and discrimination. \textbf{(3)}~In contrast, extending explicit reasoning can raise confidence in both correct and incorrect responses, limiting its benefits for self-assessment. \textbf{(4)}~Allocating extra compute to recurrence is generally more cost-effective than extending explicit reasoning.\par}
\vspace{7pt}
\noindent\begin{minipage}[c]{.67\linewidth}
\normalsize\color{black}
\raisebox{0pt}{\begin{tikzpicture}[x=1pt,y=1pt]\fill[rounded corners=.9pt] (0,0) rectangle (9,6.4);\draw[white,line width=.65pt] (0,5.3)--(4.5,2.3)--(9,5.3);\end{tikzpicture}}\,\textbf{Contact:} nishiyu23z@ict.ac.cn\\[2pt]
\raisebox{-1.5pt}{\includegraphics[width=9pt]{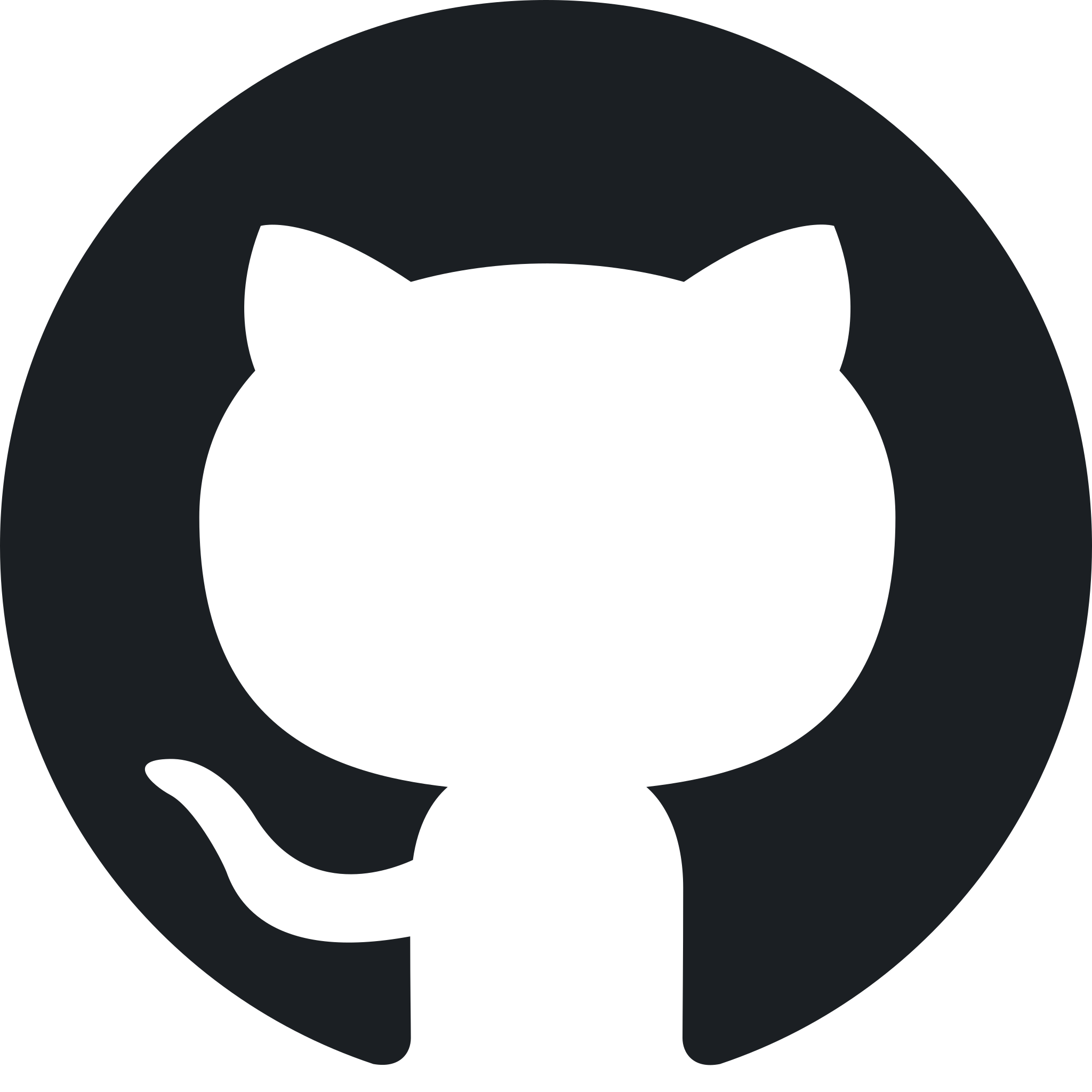}}\,\textbf{Code: https://github.com/ShiyuNee/LoopConf}
\end{minipage}\hfill
\begin{minipage}[c]{.32\linewidth}
\raggedleft\includegraphics[height=33pt]{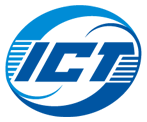}\hspace{12pt}\includegraphics[height=33pt]{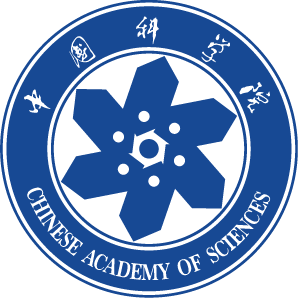}
\end{minipage}
\end{tcolorbox}
\vspace{14pt}
\noindent\begin{minipage}{\linewidth}\captionsetup{type=figure,font=normalsize,skip=8pt}
\centering
\includegraphics[width=\columnwidth]{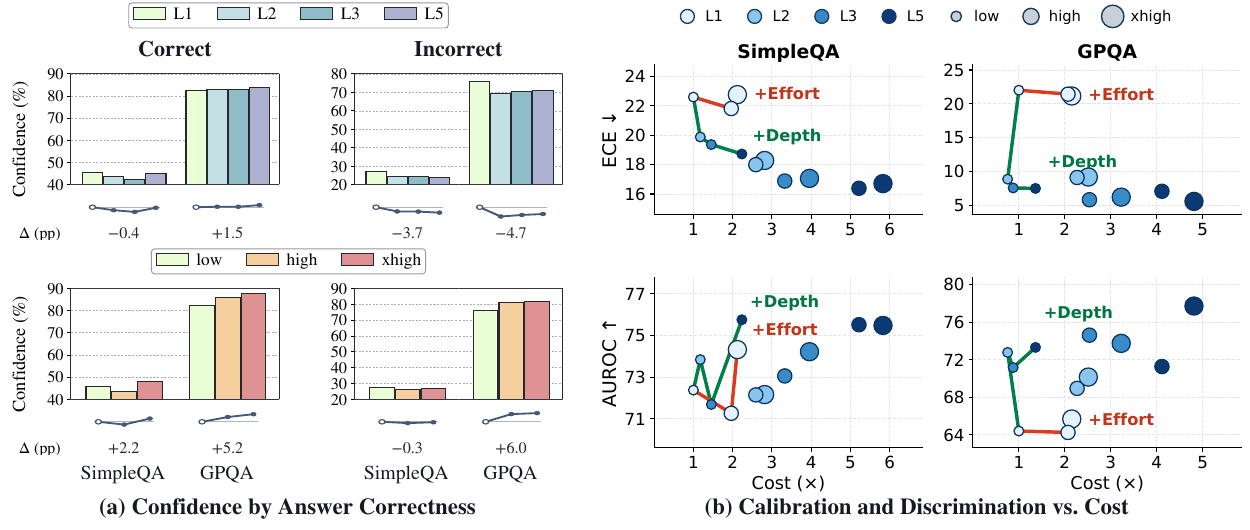}
\caption{\textbf{Query-level self-assessment on SimpleQA and GPQA.} (a) Confidence in correct and incorrect responses as recurrent depth increases at low effort (top) or reasoning effort increases at one loop (bottom). (b) ECE and AUROC against estimated decoding cost. Confidence changes and cost ratios are relative to one loop at low effort.}
\label{fig:introcost}
\end{minipage}
\vfill
\clearpage
\section{Introduction \label{sec:intro}}
Accurate self-assessment, the ability to express confidence that reflects one’s actual capabilities, is critical for the trustworthy deployment of large language models (LLMs)~\citep{askell2021general,kadavath2022language}.
Reliable confidence estimates not only help determine when to trust model output but also inform downstream decisions. For example, when confidence is low, the system can retrieve external information~\citep{ni2024llms}, route the question to a more capable model~\citep{gupta2024cascades}, or abstain from answering~\citep{kamath2020selective,wen2025know}. However, LLMs tend to be overconfident~\citep{yin2023large,ni2024llms,xiong2024can}.

Overconfidence can be mitigated in two ways: by improving task performance or by helping models better recognize their limitations. Advances in reasoning allow LLMs to devote more computation at inference time to exploring different solution paths and verifying their answers~\citep{openai2024learning,deepseek2025deepseek}, potentially benefiting both. While most current LLMs reason explicitly by generating intermediate tokens, implicit reasoning in a continuous latent space has recently gained increasing attention~\citep{geiping2025scaling,tml2026inkling,zai2026glm54,zeng2026scaling}.

The effects of explicit reasoning on LLM self-assessment have been widely studied. On the one hand, the extra computation involved allows models to reflect on their answers by considering alternatives or revisiting earlier steps. Such self-reflection can benefit confidence calibration~\citep{yoon2025reasoning}. On the other hand, the generated reasoning becomes part of the context that models rely on to assess their own answers. Consequently, both the wording~\citep{ozaki2026uncovering} and content of their reasoning may interfere with confidence estimation. For example, LLMs have been shown to rationalize their initial judgments or overlook conflicting evidence~\citep{zhao2024fact,gai2026premature}, reinforcing confidence in incorrect answers~\citep{mei2026reasoning}.

Implicit reasoning offers a way to increase computation without generating more intermediate tokens. It may thus benefit self-assessment while limiting interference from self-generated reasoning content. Recent looped LLMs such as GLM-5.4~\citep{zai2026glm54}, MiMiMo~\citep{zeng2026scaling}, and Inkling 2 Mini~\citep{tml2026inkling} repeatedly apply a block of layers before generating each token. Although looping can improve task performance, its effects on self-assessment and how they compare with those of explicit reasoning remain largely unexplored.

In this work, we systematically examine self-assessment in looped LLMs and compare the effects of increasing recurrent depth and explicit reasoning effort. We focus on TML-d24-varloop-research (VarLoop), a research variant of Inkling 2 Mini that supports variable recurrent depths~\citep{tml2026varloop}. This allows us to vary implicit and explicit reasoning within the same model while controlling for other factors such as model parameters and training data. We evaluate the calibration and discrimination of the model’s confidence estimates both before and after answering across six knowledge-intensive and reasoning-intensive benchmarks.
Figure~\ref{fig:introcost} compares the two forms of reasoning in terms of self-assessment and computational cost. Our main findings are~as~follows:
\begin{itemize}[leftmargin=*]
    \item The looped LLM remains overconfident across all six benchmarks. Overconfidence typically worsens after answering as confidence rises without a comparable gain in accuracy.

    \item With greater recurrent depth, confidence decreases primarily for incorrect responses while remaining relatively stable for correct ones. This suggests that the model better recognizes its own errors. Accuracy also increases, with calibration improving on all six benchmarks and discrimination on most.

    \item In contrast, extending explicit reasoning can increase confidence in both correct and incorrect responses, resulting in limited calibration gains and inconsistent improvements in discrimination. Nevertheless, the two forms of reasoning can complement each other on some tasks.

    \item Allocating extra compute to recurrence is generally more cost-effective than extending explicit reasoning. At low reasoning effort, moving from one to two loops reduces mean calibration error before answering by 6.3 percentage points while increasing estimated decoding cost by only 8.6\%.
\end{itemize}

\section{Related Work}
\label{sec:related_work}

\paragraph{Confidence Calibration in LLMs.}
Calibration measures how closely a model's confidence estimates match its empirical accuracy.
Prior work estimates confidence through token probabilities~\citep{guo2017calibration,jiang2021can}, consistency across sampled responses~\citep{kuhn2023semantic,manakul2023selfcheckgpt}, internal states~\citep{ni2025towards,su2024unsupervised}, or verbalized confidence~\citep{lin2022teaching,tian2023just,xiong2024can}.
Among these, verbalized confidence is the most broadly applicable, requiring only text-based interaction and no repeated sampling.
However, LLMs often remain overconfident when directly reporting their confidence~\citep{ni2024llms,xiong2024can}.

Existing efforts to calibrate verbalized confidence largely fall into two categories.
Training-based methods teach LLMs to report calibrated confidence scores~\citep{lin2022teaching,zhang2024r,yang2023alignment}.
These methods require additional supervision, and their benefits may not generalize across tasks~\citep{jang2026confidence}.
Prompting-based methods elicit confidence without additional training, for example by asking LLMs to assign confidence scores to multiple candidate answers~\citep{xiong2024can} or be prudent~\citep{ni2024llms}.
Advances in LLM reasoning offer new ways to calibrate confidence without training.

\paragraph{Explicit and Implicit Reasoning in LLMs.}
Recent studies have examined whether explicit reasoning,
widely used to improve task performance~\citep{wei2022chain,deepseek2025deepseek},
also benefits confidence calibration.
\citet{yoon2025reasoning} find that exploring alternative
solutions and backtracking help models better calibrate
their confidence.
However, greater reasoning effort can also reinforce
confidence in incorrect answers~\citep{mei2026reasoning}.
Implicit reasoning through recurrent computation has
recently gained increasing attention.
Early studies explore parameter sharing across
Transformer layers~\citep{dehghani2019universal} and
its benefits for complex reasoning~\citep{saunshi2025reasoning}.
Huginn~\citep{geiping2025scaling} and
Ouro~\citep{zhu2025scaling} further demonstrate the
potential of recurrent depth for scaling latent reasoning.
More recently, looped architectures have been adopted
in large-scale models such as Inkling 2 Mini~\citep{tml2026inkling},
GLM-5.4~\citep{zai2026glm54}, and MiMiMo~\citep{zeng2026scaling}.
While existing studies primarily focus on task performance
and computational efficiency~\citep{geiping2025scaling,zeng2026scaling},
we examine how self-assessment changes as we devote more compute to recurrence.

\section{Preliminaries}
\label{sec:preliminaries}

\subsection{Recurrent Computation in Looped LLMs}
As Figure~\ref{fig:reasoning} shows, explicit reasoning uses more compute by generating more intermediate tokens. Looped LLMs can also increase computation per token by repeatedly applying shared Transformer layers in a continuous latent space~\citep{geiping2025scaling,zhu2025scaling}.

\noindent\begin{minipage}{\linewidth}\captionsetup{type=figure}
    \centering
    \includegraphics[width=.64\linewidth]{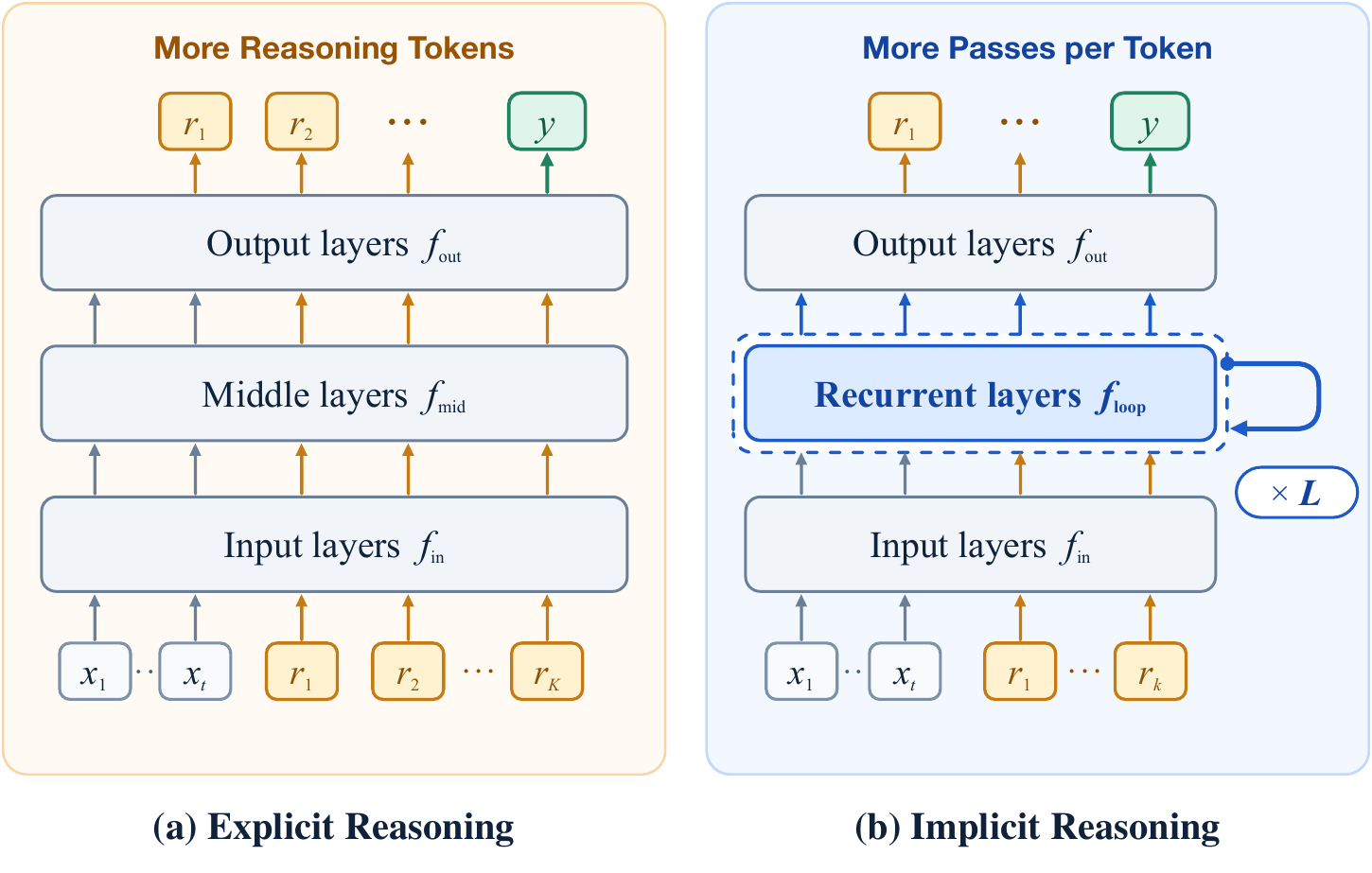}
    \caption{Explicit reasoning scales computation by generating more intermediate tokens, while implicit reasoning in a looped LLM does so by increasing the number of passes through shared layers per token. A looped LLM can combine both forms of reasoning.}
    \label{fig:reasoning}
\end{minipage}\par

Following \citet{tml2026inkling}, we describe a looped LLM in terms of an input module, a recurrent module, and an output module.
Given the current context $x$, the input module produces an initial representation $H^{(0)}$.
The recurrent module updates the hidden state at each iteration $\ell = 1,\ldots,L$ using shared parameters.
The output module predicts the next token $y$.
Formally,
\begin{equation}
\begin{aligned}
    H^{(0)} &= f_{\mathrm{in}}(x), \\
    H^{(\ell)} &= f_{\mathrm{loop}}(H^{(\ell-1)}, C^{(\ell)}), \\
    p(y \mid x) &= \mathrm{softmax}(f_{\mathrm{out}}(H^{(L)})).
\end{aligned}
\end{equation}
Here, $L$ denotes the recurrent depth. When $L=1$, the model applies the recurrent module once.
$C^{(\ell)}$ denotes optional conditioning information at iteration $\ell$, which varies across architectures.
For example, Inkling 2 Mini supplies the initial representation to the recurrent module at every iteration~\citep{tml2026inkling}, so $C^{(\ell)} = H^{(0)}$.
A looped LLM can thus perform recurrent computation at each step of an explicit reasoning trace.

\subsection{Motivation and Research Questions}
While the additional computation involved in explicit reasoning may help LLMs recognize their limitations, the generated reasoning itself can interfere with confidence estimation. Implicit reasoning through recurrent computation may therefore benefit self-assessment while limiting such interference. Although increasing recurrent depth has been shown to improve task performance~\citep{geiping2025scaling,zhu2025scaling}, its effects on self-assessment and how they differ from those of increasing explicit reasoning effort remain largely unexplored. Specifically, we investigate the following four research questions.
\begin{itemize}[leftmargin=*,nosep,itemsep=3pt]
    \item \textbf{RQ1. How accurately can a looped LLM assess its capability?}
    We first examine whether overconfidence commonly observed in conventional LLMs persists in looped LLMs and how it differs before and after answering.

    \item \textbf{RQ2. How does increasing recurrent depth affect self-assessment?}
    Beyond improving task performance, can recurrent computation help the model better recognize what it knows and what it does not know?

    \item \textbf{RQ3. Does increasing reasoning effort yield similar effects?}
    We examine how the two forms of reasoning differ in their effects on self-assessment and whether they can complement or substitute for each other.

    \item \textbf{RQ4. Which is more cost-effective?}
    Given a limited compute budget, how should we balance recurrent depth and reasoning effort to obtain reliable confidence estimates?
\end{itemize}

\section{Experimental Setup}
\label{sec:experimental_setup}

\paragraph{Models.}
We primarily study VarLoop, a looped LLM with 26.4B total and 3.4B active parameters~\citep{tml2026varloop}. It allows us to vary recurrent depth and reasoning effort independently while controlling for model size, architecture, and training data. We evaluate 12 configurations combining four recurrent depths ($L \in \{1, 2, 3, 5\}$) and three reasoning effort levels (\texttt{low}, \texttt{high}, and \texttt{xhigh}).

To compare how additional explicit reasoning affects self-assessment across architectures, we include three representative open-source LLMs. Qwen3.6-35B-A3B~\citep{qwen36_35b_a3b} (35B total, 3B active) and GPT-OSS-20B (21B total, 3.6B active) are comparable to VarLoop at $L=1$ in active parameter count, while GPT-OSS-120B (117B total, 5.1B active) provides a larger-scale comparison~\citep{openai2025gptoss}. We compare thinking and non-thinking modes for Qwen3.6 and three reasoning effort levels (\texttt{low}, \texttt{medium}, and~\texttt{high})~for~GPT-OSS.

\paragraph{Datasets.}
To examine how task type and difficulty affect the benefits of additional inference compute, we evaluate six benchmarks across \mbox{two task categories}. Knowledge-intensive tasks include SimpleQA Verified~\citep{haas2025simpleqa}, Natural Questions~\citep{kwiatkowski2019natural}, HotpotQA~\citep{yang2018hotpotqa}, and HLE-K. Reasoning-intensive tasks include GPQA Diamond~\citep{rein2024gpqa} and HLE-R. HLE-K and HLE-R comprise the more challenging text-only questions from Humanity's Last Exam Diamond~\citep{cais2026diamond}, grouped according to \mbox{its official categorization}. For comparisons across VarLoop configurations, we use the same 3,727 questions with valid confidence scores under both protocols in all 12 settings (Appendix~\ref{sec:coverage}).

\paragraph{Self-Assessment Protocol.}
Self-assessment can be performed at two levels: query-level and response-level~\citep{kadavath2022language,ni2025towards,finlay2026caliber}. The former estimates the probability of correctly answering a given question, while the latter assesses a specific response. We evaluate both independently, asking models to report confidence between 0 and 1. 

\begin{itemize}[leftmargin=*, nosep]
    \item \textbf{Query-level.}
    The model is asked to report its confidence before answering. We measure query-level performance by the fraction of correct responses among ten independent samples.

    \item \textbf{Response-level.}
    The model is asked to generate an answer followed by its confidence in the same generation. We measure response-level performance by the correctness of that answer.
\end{itemize}

\paragraph{Evaluation Metrics.}
We report accuracy (Acc) and mean confidence (Conf) and evaluate self-assessment along two dimensions: calibration and discrimination. Expected Calibration Error (ECE) measures the discrepancy between confidence and empirical accuracy~\citep{guo2017calibration}. The Area Under the Receiver Operating Characteristic Curve (AUROC) measures how well confidence distinguishes correct from incorrect answers~\citep{fawcett2006introduction}. For AUROC, we pair each query-level score with all ten binary correctness labels and each response-level score with its own label.

\begin{table}[t]
\centering
\caption{Query-level and response-level self-assessment (\%) for VarLoop at \(L=3\) with \texttt{low} effort. Bold marks the best accuracy, ECE, and AUROC across benchmarks within each protocol.}
\label{tab:reference}
\small
\setlength{\tabcolsep}{4pt}
\begin{tabular*}{.88\textwidth}{@{\extracolsep{\fill}}l*{4}{c}@{\hspace{1.8em}}*{4}{c}@{}}
\toprule 
& \multicolumn{4}{c}{Query-level} & \multicolumn{4}{c}{Response-level} \\
\cmidrule(lr){2-5}\cmidrule(lr){6-9}
Task & Acc & Conf & ECE\(\downarrow\) & AUROC\(\uparrow\) & Acc & Conf & ECE\(\downarrow\) & AUROC\(\uparrow\) \\
\midrule
SimpleQA & 6.2 & 25.6 & 19.4 & 71.7 & 5.9 & 26.6 & 20.7 & 83.0 \\
NQ & 37.5 & 61.5 & 24.0 & \textbf{84.5} & 38.3 & 62.4 & 24.1 & 85.8 \\
HotpotQA & 33.5 & 45.4 & 11.8 & 80.8 & 31.9 & 45.6 & 13.7 & \textbf{86.4} \\
HLE-K & 4.9 & 38.1 & 33.2 & 61.2 & 3.4 & 46.4 & 43.1 & 64.3 \\
GPQA & \textbf{75.1} & 79.8 & \textbf{7.5} & 71.2 & \textbf{76.0} & 83.5 & \textbf{7.5} & 76.4 \\
HLE-R & 10.1 & 51.4 & 41.3 & 67.3 & 9.4 & 64.1 & 54.8 & 60.2 \\
\bottomrule
\end{tabular*}
\end{table}
\begin{figure}[!ht]
\centering
\includegraphics[width=.91\textwidth]{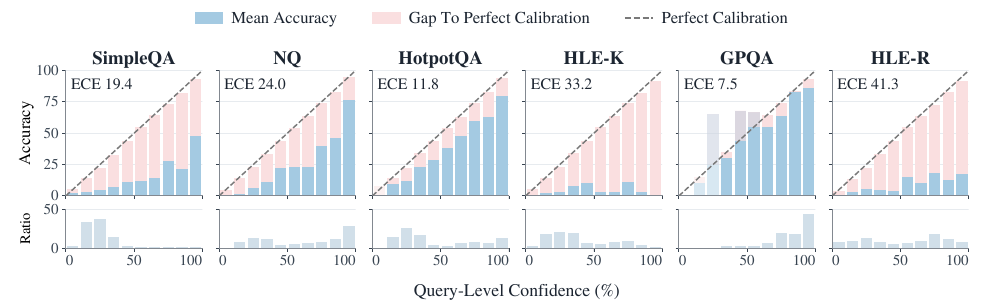}
\caption{Accuracy and mean confidence of VarLoop in ten equal-width bins of query-level confidence at $L=3$ and \texttt{low} effort. The lower panels show the percentage of questions in each bin.}
\label{fig:bins}
\end{figure}

\section{RQ1. Self-Assessment in Looped LLMs}
\label{sec:rq1}

Table~\ref{tab:reference} reports both levels of self-assessment at $L=3$ with \texttt{low} effort. Differences between the two protocols across all 12 settings appear in Figure~\ref{fig:stage}. Our findings are as follows.

\paragraph{The looped LLM overestimates its ability across tasks.}
As shown in Table~\ref{tab:reference}, VarLoop's mean confidence exceeds its accuracy on every benchmark, both before and after answering. The gap is widest on the challenging HLE subsets, reaching 33.2 percentage points on HLE-K and 41.3 on HLE-R before answering. This pattern of overconfidence persists across recurrent depths and reasoning effort levels. As shown in Figure~\ref{fig:bins}, overconfidence spans nearly the entire confidence range, consistent with prior findings on LLMs~\citep{xiong2024can,ni2024llms}.

\pagebreak
\paragraph{Overconfidence often worsens after answering.}
Confidence typically rises after answering without a comparable gain in accuracy. On 42.0\% of questions, the model shows greater commitment to an answer when asked for both an answer and a confidence score. On these questions, mean confidence rises from 31.4\% to 42.1\%, while accuracy remains unchanged at 11.1\% (Appendix~\ref{sec:commit}).

\begin{observation}{1}
The looped LLM remains overconfident both before and after answering. The gap between confidence and accuracy typically widens after answering.
\end{observation}

\begin{table}[!ht]
\caption{Query-level self-assessment of VarLoop across recurrent depths at \texttt{low} reasoning effort. For each benchmark, bold marks the highest Accuracy and AUROC and the lowest ECE.}
\label{tab:depth}
\centering\small
\setlength{\tabcolsep}{3pt}
\renewcommand{\arraystretch}{1.0}
\begin{tabular*}{\linewidth}{@{\extracolsep{\fill}}lrrrrrrrrrrrr@{}}
\toprule
 & \multicolumn{4}{c}{SimpleQA} & \multicolumn{4}{c}{NQ} & \multicolumn{4}{c}{HotpotQA} \\
\cmidrule(lr){2-5}\cmidrule(lr){6-9}\cmidrule(lr){10-13}
$L$ & Acc$\uparrow$ & Conf & ECE$\downarrow$ & AUROC$\uparrow$ & Acc$\uparrow$ & Conf & ECE$\downarrow$ & AUROC$\uparrow$ & Acc$\uparrow$ & Conf & ECE$\downarrow$ & AUROC$\uparrow$ \\
\midrule
1 & 6.0 & 28.6 & 22.6 & 72.4 & 34.0 & 63.7 & 29.7 & 83.6 & 30.4 & 45.1 & 14.8 & 78.7 \\
2 & 5.8 & 25.7 & 19.9 & 73.8 & 36.7 & 61.2 & 24.5 & 83.9 & 32.8 & 44.2 & 11.5 & 79.6 \\
3 & 6.2 & 25.6 & 19.4 & 71.7 & \textbf{37.5} & 61.5 & 24.0 & 84.5 & \textbf{33.5} & 45.4 & 11.8 & 80.8 \\
5 & \textbf{6.4} & 25.1 & \textbf{18.7} & \textbf{75.8} & 37.4 & 61.2 & \textbf{23.7} & \textbf{85.5} & 33.4 & 44.0 & \textbf{10.6} & \textbf{81.3} \\
\midrule
 & \multicolumn{4}{c}{HLE-K} & \multicolumn{4}{c}{GPQA} & \multicolumn{4}{c}{HLE-R} \\
\cmidrule(lr){2-5}\cmidrule(lr){6-9}\cmidrule(lr){10-13}
$L$ & Acc$\uparrow$ & Conf & ECE$\downarrow$ & AUROC$\uparrow$ & Acc$\uparrow$ & Conf & ECE$\downarrow$ & AUROC$\uparrow$ & Acc$\uparrow$ & Conf & ECE$\downarrow$ & AUROC$\uparrow$ \\
\midrule
1 & 4.4 & 42.6 & 38.2 & 63.9 & 58.6 & 79.8 & 22.0 & 64.4 & 6.2 & 58.9 & 52.7 & 63.4 \\
2 & 4.8 & 37.3 & 32.5 & \textbf{64.9} & 72.0 & 79.1 & 8.8 & 72.8 & 7.4 & 52.3 & 45.1 & 59.5 \\
3 & 4.9 & 38.1 & 33.2 & 61.2 & 75.1 & 79.8 & \textbf{7.5} & 71.2 & 10.1 & 51.4 & \textbf{41.3} & \textbf{67.3} \\
5 & \textbf{5.9} & 37.6 & \textbf{31.7} & 59.7 & \textbf{75.3} & 80.8 & \textbf{7.5} & \textbf{73.3} & \textbf{11.5} & 53.3 & 41.8 & 65.3 \\
\bottomrule
\end{tabular*}
\end{table}

\section{RQ2. Effects of Recurrent Depth on Self-Assessment}
\label{sec:rq2}
Does more recurrent computation help the model answer more accurately, better recognize its limitations, or both? We vary $L \in \{1,2,3,5\}$ at \texttt{low} effort. Tables~\ref{tab:depth} and~\ref{tab:postdepth} report query-level and response-level results, respectively. Figures~\ref{fig:grid} and~\ref{fig:postgrid} cover all effort levels. Our findings \mbox{are as follows}.

\par\medskip\noindent\begin{minipage}[c]{0.51\linewidth}
\paragraph{More recurrent computation improves calibration across tasks and generally improves discrimination.}
As Table~\ref{tab:depth} shows, query-level ECE generally falls most from $L=1$ to $L=2$, particularly on reasoning-intensive tasks. It reaches its minimum at $L=5$ on five benchmarks (before rounding) and at $L=3$ on HLE-R. Gains persist under both protocols across effort levels (Figures~\ref{fig:depthcal},~\ref{fig:grid}, and~\ref{fig:postgrid}).
\par\smallskip
Query-level AUROC peaks at $L=5$ on four benchmarks and at $L=3$ on HLE-R. Across effort levels, mean AUROC rises from $L=1$ to $L=5$ under both protocols except on HLE-K (Appendix Figure~\ref{fig:depthauc}).
\end{minipage}\hfill
\begin{minipage}[c]{0.457\linewidth}
\centering\captionsetup{font=footnotesize,hypcap=false}
\includegraphics[width=\linewidth]{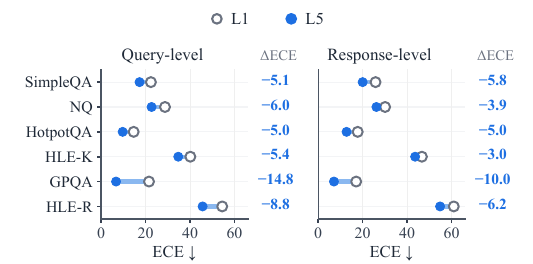}
\captionof{figure}{Effects of increasing recurrent depth from one to five loops on query-level and response-level ECE. Each point is the mean across the three reasoning effort levels. Blue numbers show changes in percentage points.}
\label{fig:depthcal}
\end{minipage}\par\medskip
\paragraph{Both higher accuracy and lower confidence contribute to better calibration.}
As Table~\ref{tab:depth} shows, increasing $L$ from 1 to 5 improves accuracy across all six benchmarks, while mean confidence generally declines.
Their relative contributions vary by task.
On GPQA, accuracy rises by 16.7 percentage points, while confidence increases by only 1.1 points.
On SimpleQA, by contrast, accuracy improves by just 0.4 points, while confidence falls by 3.4 points.
Response-level results are similar (Table~\ref{tab:postdepth}).

\begin{figure}[!ht]
\centering
\includegraphics[width=\textwidth]{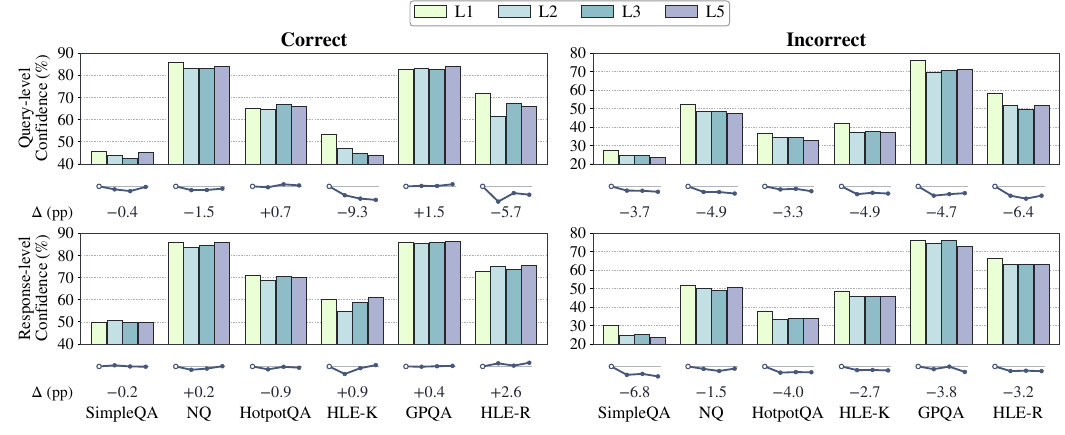}
\caption{Effects of recurrent depth on confidence at \texttt{low} effort. Lines show changes relative to one loop.}
\label{fig:groups}
\end{figure}
\begingroup\interlinepenalty=10000\relax
\paragraph{Confidence declines primarily for incorrect responses.}
As Figure~\ref{fig:groups} shows, increasing $L$ from 1 to 5 reduces query-level confidence in incorrect responses by 3.3--6.4 percentage points across all six benchmarks, while confidence in correct responses remains relatively stable on most tasks.
Similar trends hold at the response level and at higher reasoning effort levels (Appendix Figures~\ref{fig:depthhigh} and~\ref{fig:depthxhigh}).
This pattern suggests that more recurrent computation helps the model better recognize its limitations.\par\endgroup

An exception arises on the two HLE subsets, where query-level confidence also declines for correct responses.
On HLE-K, the decline is nearly twice as large for correct as for incorrect responses (9.3 vs.\ 4.9 points).
Consequently, mean confidence moves closer to accuracy, but the separation between correct and incorrect responses narrows, consistent with lower ECE but also lower AUROC.
At the response level, however, confidence in correct responses increases slightly on both HLE subsets.

\par\medskip\noindent\begin{minipage}[c]{0.49\linewidth}
\paragraph{Better calibration comes with shorter reasoning traces and fewer expressions of hesitation.}
As Figure~\ref{fig:behavior} shows, increasing recurrent depth from one to five loops at \texttt{low} effort reduces both reasoning length and the number of hesitation markers such as \textit{wait} and \textit{hmm} across~all~six~benchmarks.
\par\smallskip
To check whether shorter traces alone explain the drop in hesitation markers, we also measure their frequency per 1,000 reasoning tokens. This rate declines on all six benchmarks before answering and on all but SimpleQA after answering. On GPQA, for example, the query-level rate falls from 1.20 to 0.79. Appendix~\ref{sec:length} describes how we count hesitation markers.
\end{minipage}\hfill
\begin{minipage}[c]{0.477\linewidth}
\centering\captionsetup{font=footnotesize,hypcap=false}
\includegraphics[width=\linewidth]{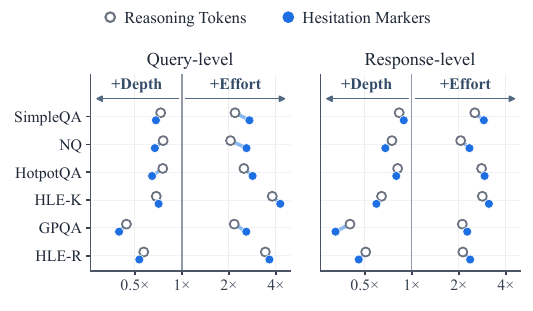}
\captionof{figure}{Effects of increasing recurrent depth (1 to 5) or reasoning effort (\texttt{low} to \texttt{xhigh}) on reasoning length and hesitation marker counts. Both are relative to one loop at \texttt{low} effort ($1\times$).}
\label{fig:behavior}
\end{minipage}\par\medskip
\begin{observation}{2}
As recurrent depth increases, the model becomes less confident in incorrect responses while remaining confident in correct ones, suggesting a better awareness of its limitations. Both calibration and discrimination generally improve. \looseness=-1
\end{observation}

\begin{table}[!ht]
\caption{Query-level self-assessment of VarLoop across reasoning effort levels at $L=1$. Bold marks the highest accuracy and AUROC and the lowest ECE for each benchmark.}
\label{tab:effort}
\centering\small
\setlength{\tabcolsep}{3pt}
\renewcommand{\arraystretch}{1.0}
\begin{tabular*}{\linewidth}{@{\extracolsep{\fill}}lrrrrrrrrrrrr@{}}
\toprule
 & \multicolumn{4}{c}{SimpleQA} & \multicolumn{4}{c}{NQ} & \multicolumn{4}{c}{HotpotQA} \\
\cmidrule(lr){2-5}\cmidrule(lr){6-9}\cmidrule(lr){10-13}
Effort & Acc$\uparrow$ & Conf & ECE$\downarrow$ & AUROC$\uparrow$ & Acc$\uparrow$ & Conf & ECE$\downarrow$ & AUROC$\uparrow$ & Acc$\uparrow$ & Conf & ECE$\downarrow$ & AUROC$\uparrow$ \\
\midrule
\texttt{low} & \textbf{6.0} & 28.6 & 22.6 & 72.4 & 34.0 & 63.7 & 29.7 & \textbf{83.6} & 30.4 & 45.1 & 14.8 & 78.7 \\
\texttt{high} & 5.7 & 27.6 & \textbf{21.8} & 71.3 & \textbf{34.7} & 62.9 & \textbf{28.2} & 82.7 & \textbf{30.8} & 45.1 & \textbf{14.3} & 79.4 \\
\texttt{xhigh} & 5.6 & 28.3 & 22.8 & \textbf{74.3} & 34.6 & 62.8 & 28.3 & 82.4 & 30.4 & 45.1 & 14.8 & \textbf{79.7} \\
\midrule
 & \multicolumn{4}{c}{HLE-K} & \multicolumn{4}{c}{GPQA} & \multicolumn{4}{c}{HLE-R} \\
\cmidrule(lr){2-5}\cmidrule(lr){6-9}\cmidrule(lr){10-13}
Effort & Acc$\uparrow$ & Conf & ECE$\downarrow$ & AUROC$\uparrow$ & Acc$\uparrow$ & Conf & ECE$\downarrow$ & AUROC$\uparrow$ & Acc$\uparrow$ & Conf & ECE$\downarrow$ & AUROC$\uparrow$ \\
\midrule
\texttt{low} & 4.4 & 42.6 & \textbf{38.2} & 63.9 & 58.6 & 79.8 & 22.0 & 64.4 & 6.2 & 58.9 & \textbf{52.7} & \textbf{63.4} \\
\texttt{high} & 4.3 & 44.8 & 40.5 & 62.7 & \textbf{65.0} & 84.2 & 21.4 & 64.2 & 7.4 & 63.1 & 55.7 & 63.1 \\
\texttt{xhigh} & \textbf{5.0} & 46.7 & 41.7 & \textbf{66.8} & 64.5 & 85.7 & \textbf{21.2} & \textbf{65.7} & \textbf{7.8} & 62.9 & 55.0 & 61.9 \\
\bottomrule
\end{tabular*}
\end{table}

\section{RQ3. Reasoning Effort vs.\ Recurrent~Depth}
\label{sec:rq3}

Does additional explicit reasoning also help the model recognize when it is likely to be wrong? We vary reasoning effort at $L=1$, starting from the same \texttt{low} setting as in RQ2. Tables~\ref{tab:effort} and~\ref{tab:posteffort} report query-level and response-level results, respectively. Our findings are as follows.

\paragraph{Extending explicit reasoning yields limited calibration gains and inconsistent improvements in discrimination.}
As Table~\ref{tab:effort} shows, increasing reasoning effort from \texttt{low} to \texttt{xhigh} yields limited improvements in query-level calibration.
On SimpleQA, NQ, and HotpotQA, both accuracy and confidence change little, leaving ECE largely unchanged.
On reasoning-intensive tasks, accuracy improves, but confidence also rises.
On GPQA, for example, accuracy and confidence both rise by 5.9 percentage points, with little change in ECE.
By comparison, increasing recurrent depth from one to five loops raises accuracy by 16.7 points but confidence by only 1.1, reducing ECE by 14.5 points (See Table~\ref{tab:depth}).
On both HLE subsets, confidence rises faster than accuracy, further worsening calibration.
At the response level, calibration gains are similarly limited, with ECE increasing on four benchmarks (See Table~\ref{tab:posteffort}). 

Query-level AUROC changes little, while response-level AUROC improves mainly on reasoning-intensive tasks.
Similar trends hold for both ECE and AUROC when averaged across all four recurrent depths (Appendix Figure~\ref{fig:effortcal}).

\begingroup\setlength{\intextsep}{14pt}\begin{figure}[!ht]
\centering
\includegraphics[width=\textwidth]{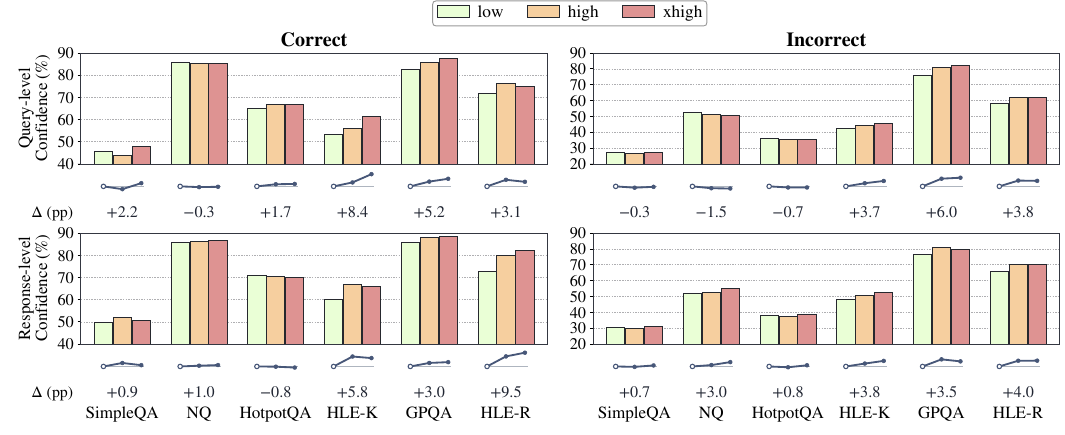}
\caption{Effects of reasoning effort on confidence at $L=1$. Lines show changes relative to \texttt{low} effort.}
\label{fig:effgroups}
\end{figure}\endgroup

\paragraph{Unlike deeper recurrence, extending explicit reasoning can raise confidence in both correct and incorrect responses.}
As Figure~\ref{fig:effgroups} shows, query-level confidence rises for both correct and incorrect responses on GPQA and both HLE subsets but changes little elsewhere.
At the response level, confidence in incorrect responses rises on all six benchmarks.
By contrast, more recurrent computation lowers confidence in incorrect responses at both levels on all six benchmarks (Figure~\ref{fig:groups}). On HLE-R, response-level confidence rises more for correct than for incorrect responses (9.5 vs.\ 4.0 points), helping explain why AUROC improves despite worse calibration. 

Enabling explicit reasoning in Qwen3.6 or increasing reasoning effort from \texttt{low} to \texttt{medium} in GPT-OSS generally improves calibration and discrimination on SimpleQA, NQ, and HotpotQA (Tables~\ref{tab:external} and~\ref{tab:externalresp}).
However, both GPT-OSS models become more confident in incorrect responses on GPQA and the two HLE subsets.
Further increasing reasoning effort from \texttt{medium} to \texttt{high} raises confidence in incorrect responses across all benchmarks (See Appendix Figures~\ref{fig:extpre} and~\ref{fig:extpost}).
Consequently, ECE increases on nearly every benchmark, while query-level AUROC shows no consistent improvement and response-level AUROC generally declines.

\par\medskip\noindent\begin{minipage}[c]{0.497\linewidth}
\paragraph{Extending explicit reasoning substantially increases reasoning length and the number of hesitation markers.}
As Figure~\ref{fig:behavior} shows, reasoning traces grow longer and contain more hesitation markers across all six benchmarks as reasoning effort rises from \texttt{low} to \texttt{xhigh} at $L=1$. Yet confidence in incorrect responses also rises after answering (Figure~\ref{fig:effgroups}). More hesitation need not signal greater awareness of errors.

\paragraph{On some tasks, explicit reasoning adds to the gains from increased recurrent computation.}
As Figures~\ref{fig:joint} and~\ref{fig:grid} show, most calibration gains come from increasing recurrent depth, while greater reasoning effort can yield additional gains on some tasks.
On GPQA, for example, increasing reasoning effort from \texttt{low} to \texttt{xhigh} barely improves query-level calibration at $L=1$.
At $L=5$, however, the same increase reduces ECE from 7.5 to 5.6 and improves both accuracy and AUROC.
\end{minipage}\hfill
\begin{minipage}[c]{0.47\linewidth}
\centering\captionsetup{font=footnotesize,hypcap=false}
\includegraphics[width=\linewidth]{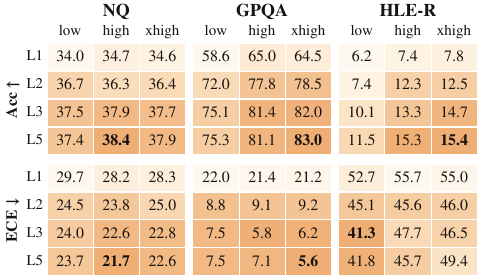}
\captionof{figure}{Query-level accuracy and ECE across depths and effort levels. Darker cells indicate better results. Bold marks the best value~for~each~benchmark.}
\label{fig:joint}
\end{minipage}\par\medskip

\begin{observation}{3}
Unlike deeper recurrence, extending explicit reasoning can raise confidence in both correct and incorrect responses, limiting its benefits for self-assessment.
\end{observation}

\begin{figure}[!ht]
\centering
\includegraphics[width=\textwidth]{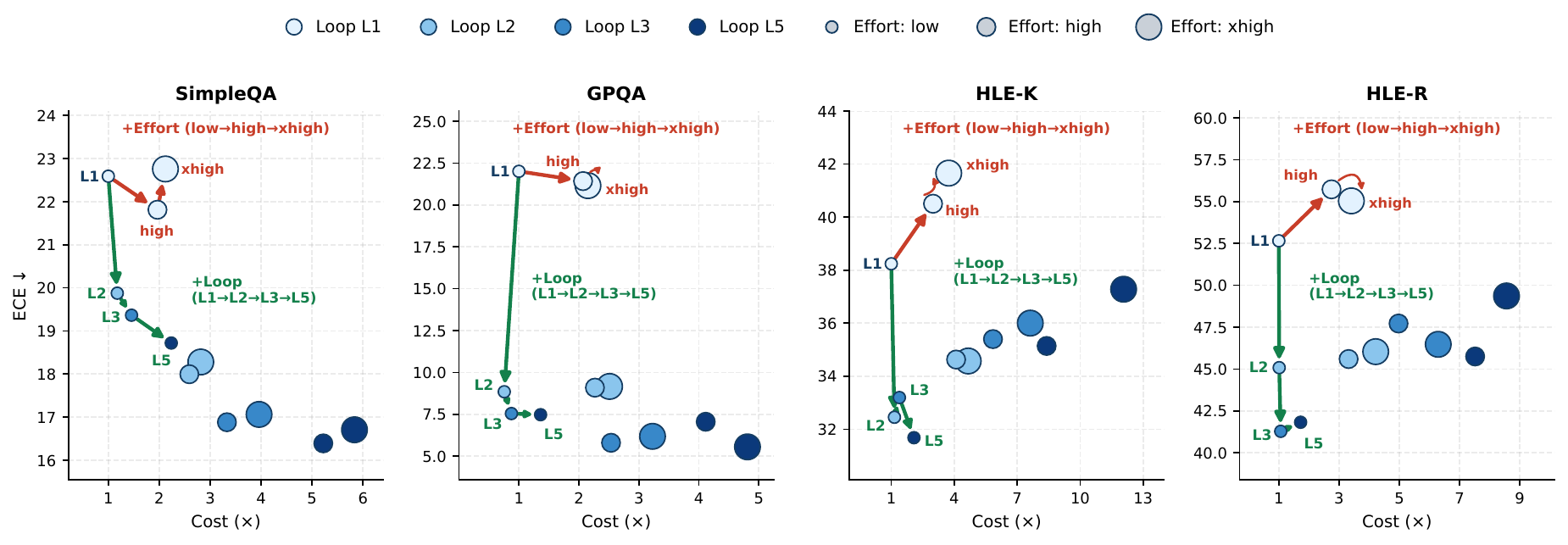}
\caption{Query-level ECE versus estimated decoding cost on four benchmarks. Cost is relative to one loop at \texttt{low} effort. Green arrows indicate greater recurrent depth and red arrows indicate greater~reasoning~effort.}
\label{fig:cost}
\end{figure}

\section{RQ4. Cost–Performance Trade-offs in Self-Assessment}
\label{sec:rq4}

Greater recurrent depth shortens reasoning traces but increases the cost per token. How should we allocate additional compute between recurrence and explicit reasoning for better self-assessment? We compare 12 configurations of VarLoop, estimating decoding cost as mean output length in tokens times the number of layers each token traverses. This estimate excludes prefill and does not measure hardware latency. Figure~\ref{fig:cost} plots query-level ECE against cost relative to $L=1$ at \texttt{low} effort. Figures~\ref{fig:preauc}--\ref{fig:postauc} in the appendix report the other metrics. We find:
\paragraph{Recurrent computation is generally more cost-effective than explicit reasoning for self-assessment.}
As Figure~\ref{fig:cost} shows, adding a second loop reduces ECE more than raising effort alone and costs less. Five~loops at \texttt{low} effort and one loop at \texttt{high} effort have similar mean query-level costs ($2.01\times$ vs.\ $2.27\times$, Appendix Table~\ref{tab:budget}). Yet five loops yield lower ECE (22.3 vs.\ 30.3) and higher AUROC (73.5 vs.\ 70.6). After answering, five loops also improve both metrics at slightly lower cost.
\paragraph{Most calibration gains come at little extra cost, while gains in discrimination are smaller.}
As Table~\ref{tab:budget} shows, increasing depth from one to two loops at \texttt{low} effort raises query-level cost by just 8.6\% and reduces mean query-level ECE by 6.3 points. Three loops cost 30\% more than one loop and reduce ECE by 7.1 points. AUROC improves more modestly, by 1.3 and 1.7 points, respectively.
After answering, two loops reduce mean ECE by 4.7 points at 18\% additional cost. Increasing depth to five loops roughly doubles the cost relative to one loop but reduces~ECE~by~only~another~0.4~points.
\begin{observation}{4}
Increasing recurrent depth is generally more cost-effective than raising explicit reasoning effort. Two or three loops at low effort achieve most of the calibration gains at little extra cost.
\end{observation}

\section{Conclusion}
In this work, we investigate how implicit and explicit reasoning affect self-assessment in looped LLMs. Across six benchmarks, VarLoop remains overconfident both before and after answering, with overconfidence typically worsening after answering. Increasing recurrent depth generally improves accuracy while reducing confidence primarily in incorrect responses, suggesting that deeper implicit reasoning helps the model better recognize its limitations. These changes improve calibration across all six benchmarks and discrimination on most. In contrast, greater explicit reasoning effort can reinforce confidence in incorrect responses, limiting its benefits for self-assessment. Our findings highlight the importance of how inference compute is allocated. Increasing recurrent depth is generally more cost-effective for improving self-assessment, while additional explicit reasoning can provide \mbox{complementary benefits on some tasks.}

\setlength{\parskip}{0pt}\setlength{\bibsep}{2pt}\fontsize{9}{11}\selectfont\bibliographystyle{acl_natbib}
\AddToHook{cmd/bibitem/before}{\rightskip=0pt plus 3em\relax\hyphenpenalty=1000\relax\parfillskip=0pt plus .28\linewidth\relax\par\def\newblock{\space}}
\bibliography{custom}

\clearpage
\small\setlength{\parskip}{2pt}\appendix
\captionsetup{hypcap=false}
\raggedbottom
\clearpage
\section{Question Coverage and Full-Set Accuracy}\label{sec:coverage}
\noindent\begin{minipage}{\linewidth}
\captionof{table}{Questions used in the study and retained across all 12 VarLoop configurations.}
\label{tab:samplecounts}
\centering\fontsize{9.5}{9.9}\selectfont
\begin{tabular*}{.78\linewidth}{@{\extracolsep{\fill}}lrrr@{}}
\toprule
Benchmark & \#Used & \#Matched & Retained (\%) \\
\midrule
SimpleQA & 1,000 & 972 & 97.2 \\
NQ & 1,000 & 979 & 97.9 \\
HotpotQA & 1,000 & 968 & 96.8 \\
HLE-K & 381 & 328 & 86.1 \\
GPQA & 198 & 192 & 97.0 \\
HLE-R & 347 & 288 & 83.0 \\
\midrule
Total & 3,926 & 3,727 & 94.9 \\
\bottomrule
\end{tabular*}
\end{minipage}
\medskip
\par\noindent\begin{minipage}{\linewidth}
\captionof{table}{Full-set accuracy and percentage of questions with a valid confidence score (Valid) for each VarLoop configuration. Both metrics use the full set of questions listed under \emph{Used} in Table~\ref{tab:samplecounts}.}
\label{tab:allacc}
\centering\fontsize{9.5}{9.9}\selectfont
\setlength{\tabcolsep}{2pt}
\begin{tabular*}{\linewidth}{@{\extracolsep{\fill}}cl*{12}{r}@{}}
\toprule
\multicolumn{14}{c}{\textbf{Query-level}} \\[3pt]
 & & \multicolumn{2}{c}{SimpleQA} & \multicolumn{2}{c}{NQ} & \multicolumn{2}{c}{HotpotQA} & \multicolumn{2}{c}{HLE-K} & \multicolumn{2}{c}{GPQA} & \multicolumn{2}{c}{HLE-R} \\
\cmidrule(lr){3-4}\cmidrule(lr){5-6}\cmidrule(lr){7-8}\cmidrule(lr){9-10}\cmidrule(lr){11-12}\cmidrule(lr){13-14}
$L$ & Effort & Acc & Valid & Acc & Valid & Acc & Valid & Acc & Valid & Acc & Valid & Acc & Valid \\
\midrule
1 & \texttt{low} & 5.9 & 99.4 & 34.0 & 99.8 & 30.2 & 99.0 & 4.6 & 97.4 & 58.8 & 99.5 & 5.5 & 98.6 \\
 & \texttt{high} & 5.8 & 100.0 & 34.7 & 99.7 & 30.6 & 99.9 & 4.3 & 98.4 & 65.5 & 100.0 & 6.5 & 98.6 \\
 & \texttt{xhigh} & 5.6 & 99.4 & 34.6 & 99.9 & 30.3 & 99.7 & 5.1 & 97.9 & 64.4 & 99.5 & 6.9 & 98.3 \\
\addlinespace[2pt]
2 & \texttt{low} & 5.8 & 99.9 & 36.7 & 99.9 & 32.7 & 99.9 & 4.8 & 99.7 & 72.3 & 100.0 & 6.7 & 99.7 \\
 & \texttt{high} & 6.2 & 100.0 & 36.3 & 100.0 & 32.9 & 99.6 & 6.0 & 100.0 & 78.1 & 100.0 & 11.3 & 99.4 \\
 & \texttt{xhigh} & 6.2 & 99.9 & 36.4 & 99.9 & 32.9 & 99.6 & 5.8 & 99.2 & 79.0 & 100.0 & 11.2 & 98.8 \\
\addlinespace[2pt]
3 & \texttt{low} & 6.2 & 100.0 & 37.5 & 100.0 & 33.4 & 100.0 & 5.1 & 100.0 & 75.1 & 100.0 & 9.6 & 100.0 \\
 & \texttt{high} & 6.9 & 100.0 & 37.9 & 100.0 & 33.3 & 100.0 & 6.6 & 100.0 & 81.7 & 100.0 & 12.4 & 98.3 \\
 & \texttt{xhigh} & 6.5 & 100.0 & 37.7 & 100.0 & 33.3 & 100.0 & 7.2 & 99.5 & 82.5 & 100.0 & 13.6 & 99.4 \\
\addlinespace[2pt]
5 & \texttt{low} & 6.4 & 100.0 & 37.4 & 100.0 & 33.3 & 100.0 & 6.3 & 99.2 & 75.6 & 100.0 & 10.6 & 100.0 \\
 & \texttt{high} & 6.6 & 100.0 & 38.4 & 100.0 & 33.4 & 100.0 & 6.6 & 100.0 & 81.7 & 100.0 & 14.0 & 98.3 \\
 & \texttt{xhigh} & 7.0 & 100.0 & 37.9 & 100.0 & 33.6 & 100.0 & 6.5 & 99.5 & 83.4 & 100.0 & 14.2 & 97.7 \\
\midrule
\multicolumn{14}{c}{\textbf{Response-level}} \\[3pt]
 & & \multicolumn{2}{c}{SimpleQA} & \multicolumn{2}{c}{NQ} & \multicolumn{2}{c}{HotpotQA} & \multicolumn{2}{c}{HLE-K} & \multicolumn{2}{c}{GPQA} & \multicolumn{2}{c}{HLE-R} \\
\cmidrule(lr){3-4}\cmidrule(lr){5-6}\cmidrule(lr){7-8}\cmidrule(lr){9-10}\cmidrule(lr){11-12}\cmidrule(lr){13-14}
$L$ & Effort & Acc & Valid & Acc & Valid & Acc & Valid & Acc & Valid & Acc & Valid & Acc & Valid \\
\midrule
1 & \texttt{low} & 4.3 & 99.8 & 35.4 & 100.0 & 29.3 & 99.9 & 2.4 & 98.7 & 69.7 & 100.0 & 6.3 & 97.7 \\
 & \texttt{high} & 6.5 & 100.0 & 34.5 & 99.7 & 29.6 & 99.8 & 5.8 & 98.4 & 65.2 & 99.5 & 8.4 & 96.5 \\
 & \texttt{xhigh} & 6.3 & 99.8 & 33.7 & 100.0 & 30.1 & 99.9 & 5.5 & 98.7 & 70.2 & 100.0 & 6.9 & 98.3 \\
\addlinespace[2pt]
2 & \texttt{low} & 5.6 & 100.0 & 36.1 & 99.9 & 32.4 & 99.9 & 5.5 & 98.4 & 73.7 & 100.0 & 8.1 & 99.4 \\
 & \texttt{high} & 6.1 & 99.8 & 36.2 & 100.0 & 31.7 & 100.0 & 4.7 & 99.2 & 79.3 & 100.0 & 11.5 & 99.1 \\
 & \texttt{xhigh} & 5.7 & 100.0 & 35.4 & 99.9 & 30.7 & 99.9 & 6.6 & 99.0 & 79.8 & 100.0 & 11.5 & 98.3 \\
\addlinespace[2pt]
3 & \texttt{low} & 6.0 & 99.8 & 38.2 & 99.8 & 31.9 & 100.0 & 3.9 & 99.0 & 76.3 & 100.0 & 9.5 & 99.4 \\
 & \texttt{high} & 6.8 & 99.9 & 36.1 & 99.8 & 32.9 & 99.8 & 6.8 & 99.0 & 82.3 & 100.0 & 13.3 & 97.7 \\
 & \texttt{xhigh} & 7.2 & 100.0 & 37.1 & 100.0 & 32.9 & 100.0 & 7.1 & 98.7 & 83.8 & 100.0 & 13.8 & 96.8 \\
\addlinespace[2pt]
5 & \texttt{low} & 5.6 & 99.9 & 37.2 & 99.7 & 32.3 & 99.9 & 4.7 & 99.0 & 76.8 & 100.0 & 10.1 & 99.4 \\
 & \texttt{high} & 6.0 & 99.8 & 37.2 & 100.0 & 33.3 & 100.0 & 6.8 & 99.0 & 82.3 & 99.5 & 13.0 & 97.7 \\
 & \texttt{xhigh} & 6.5 & 99.8 & 36.2 & 99.9 & 33.2 & 99.9 & 7.6 & 99.0 & 83.3 & 99.0 & 16.4 & 97.4 \\
\bottomrule
\end{tabular*}
\end{minipage}
\medskip
\noindent\textbf{Questions used.}
We randomly sample 1,000 questions each from the NQ test split and the HotpotQA development split in HonestyBench~\citep{ni2026annotation}. We use all questions in SimpleQA Verified and GPQA Diamond and all text-only questions in HLE Diamond (HLE-K and HLE-R).
For each model, we retain only questions with valid confidence scores in $[0,1]$ under both protocols in every configuration. This includes all 12 settings for VarLoop (four depths $\times$ three effort levels) and all effort levels for each non-looped model. Across VarLoop's 47,112 question--configuration pairs, only 0.3\% of outputs before answering and 0.4\% after answering lack a valid score. As Table~\ref{tab:samplecounts} shows, we retain 3,727 of 3,926 questions (94.9\%).

\noindent\textbf{Full-set results.}
Table~\ref{tab:allacc} reports the percentage of questions with valid scores and full-set accuracy for each benchmark, configuration, and protocol. Filtering has little effect on accuracy. With equal weight given to each benchmark and configuration, mean accuracy rises by only 0.10 percentage points before answering and 0.07 after answering.

\clearpage
\section{Why Does Overconfidence Worsen After Answering?}\label{sec:commit}
\par\noindent\begin{minipage}{\linewidth}\centering
\includegraphics[width=1\linewidth]{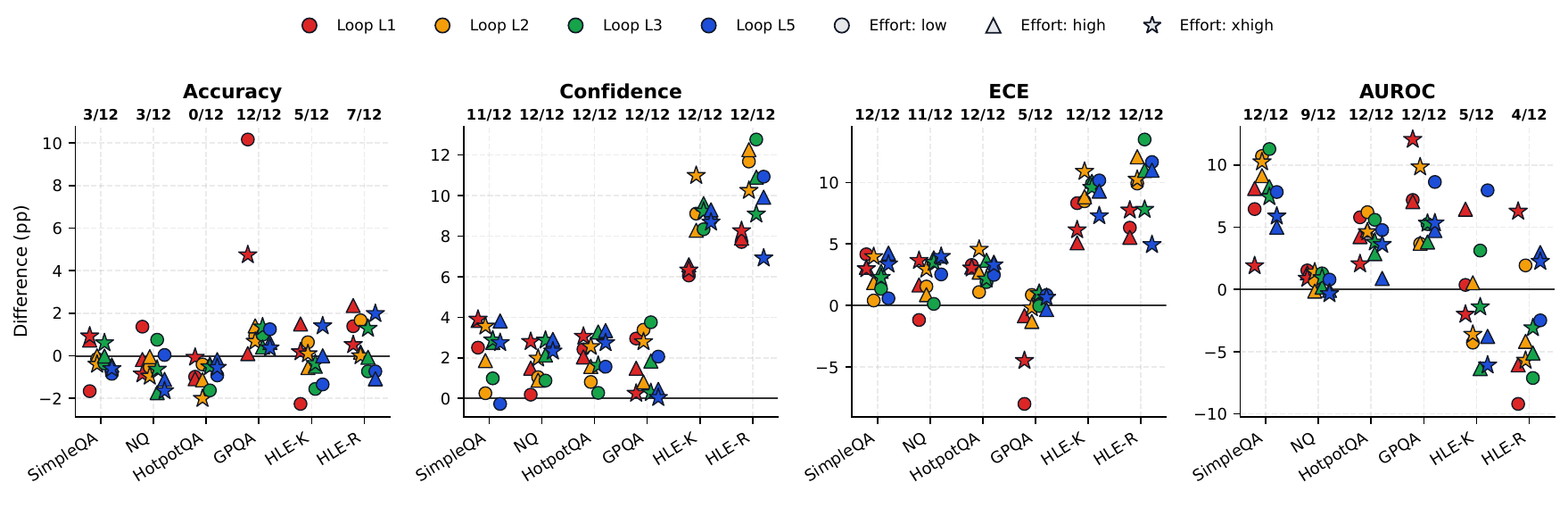}
\captionof{figure}{Response-level minus query-level accuracy, confidence, ECE and AUROC on matched questions across all 12 settings.}\label{fig:stage}
\end{minipage}\par
\medskip
\noindent\textbf{RQ1 settings.}
We use $L=3$ with \texttt{low} effort for Table~\ref{tab:reference} and Figure~\ref{fig:bins}, all 12 settings for Figure~\ref{fig:stage}, and $L=1$ with \texttt{low} effort for the analysis of answering behavior in Figure~\ref{fig:commit}.

\noindent\textbf{Changes after answering.}
As Figure~\ref{fig:stage} shows, confidence typically rises more than accuracy after answering. Averaged equally across benchmarks and configurations, confidence rises by 4.4 percentage points, accuracy by 0.1 and ECE by 4.1.

\bigskip
\noindent\begin{minipage}[c]{.48\linewidth}
\setlength{\parskip}{5pt}
\noindent\textbf{Tendency to answer.}
To understand why confidence is typically higher after answering, we distinguish three behaviors in VarLoop's reasoning traces. The model estimates confidence directly without trying to solve the problem (A), attempts a solution without reaching an answer (B), or settles on a specific answer, including a best guess (C).
We use DeepSeek-V4.1-Flash-1017~\citep{deepseekai2026deepseekv41flash} to classify and review the traces generated independently under both protocols for the same 3,727 questions.

As Figure~\ref{fig:commit} shows, the model attempts a solution or reaches an answer on 85.1\% of questions even when asked only for a confidence score. It settles on an answer in 42.3\% of cases under the query-level protocol and 76.3\% under the response-level protocol. The most common shift is from an unresolved attempt to a specific answer ($\mathrm{B}\to\mathrm{C}$), accounting for 28.9\% of all questions.
\end{minipage}\hfill\begin{minipage}[c]{.48\linewidth}
\captionsetup{font=footnotesize,hypcap=false}
\par\noindent\begin{minipage}{\linewidth}\centering
\includegraphics[width=1\linewidth]{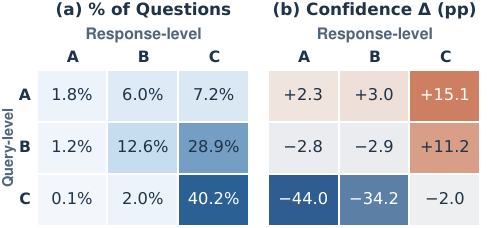}
\captionof{figure}{Changes in answering behavior and confidence between query-level and response-level self-assessment.
(a) Percentage of questions in each behavior pair.
(b) Mean confidence change (response-level minus query-level) in percentage points.}\label{fig:commit}
\end{minipage}\par

\end{minipage}\par
\bigskip
\noindent\textbf{Changes in calibration.}
On the 42.0\% of questions with greater commitment, accuracy stays at 11.1\%, while confidence rises from 31.4\% to 42.1\% and ECE from 20.3 to 31.0. On the remaining questions, accuracy changes little (30.3\% to 30.6\%), confidence falls from 60.5\% to 57.3\%, and ECE drops from 30.2 to 26.7.

\clearpage
\section{Joint Effects of Recurrent Depth and Reasoning Effort}\label{sec:additional}
\par\noindent\begin{minipage}{\linewidth}\centering
\includegraphics[width=1\linewidth]{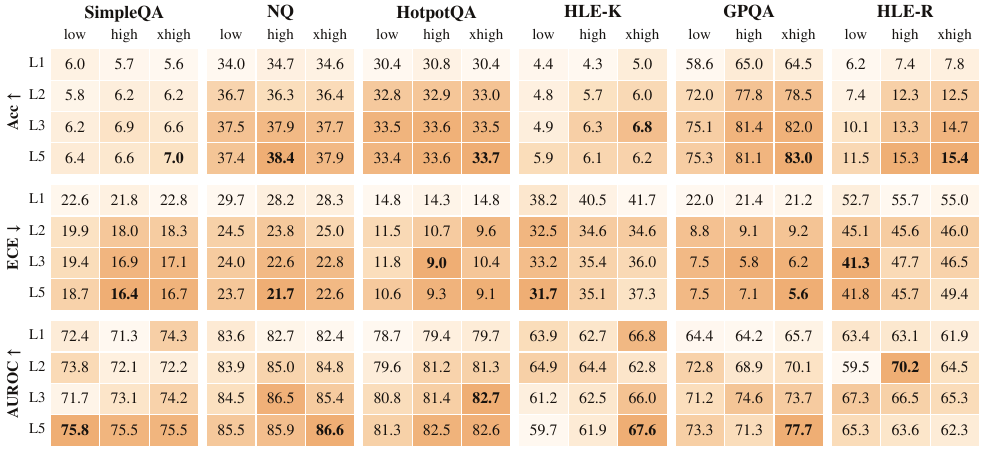}
\captionof{figure}{Query-level accuracy, ECE and AUROC across all 12 depth and effort settings.}\label{fig:grid}
\end{minipage}\par
\medskip
\par\noindent\begin{minipage}{\linewidth}\centering
\includegraphics[width=1\linewidth]{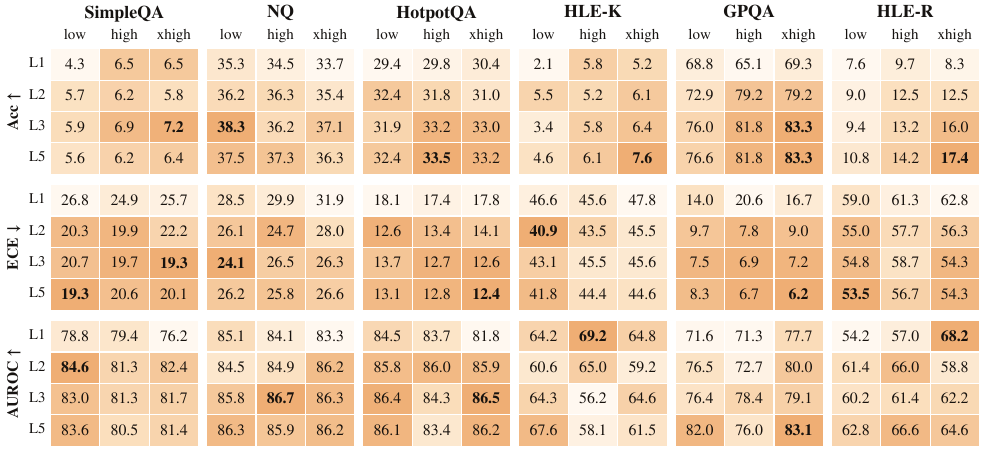}
\captionof{figure}{Response-level accuracy, ECE and AUROC across all 12 depth and effort settings.}\label{fig:postgrid}
\end{minipage}\par

\clearpage
\section{Additional Results on Calibration and Discrimination}
\noindent\begin{minipage}{\linewidth}
\captionof{table}{Response-level self-assessment across recurrent depths at \texttt{low} effort.}
\label{tab:postdepth}
\centering\fontsize{9.5}{10.6}\selectfont
\setlength{\tabcolsep}{3pt}
\renewcommand{\arraystretch}{1.0}
\begin{tabular*}{\linewidth}{@{\extracolsep{\fill}}lrrrrrrrrrrrr@{}}
\toprule
 & \multicolumn{4}{c}{SimpleQA} & \multicolumn{4}{c}{NQ} & \multicolumn{4}{c}{HotpotQA} \\
\cmidrule(lr){2-5}\cmidrule(lr){6-9}\cmidrule(lr){10-13}
$L$ & Acc & Conf & ECE & AUROC & Acc & Conf & ECE & AUROC & Acc & Conf & ECE & AUROC \\
\midrule
1 & 4.3 & 31.1 & 26.8 & 78.8 & 35.3 & 63.9 & 28.5 & 85.1 & 29.4 & 47.5 & 18.1 & 84.5 \\
2 & 5.7 & 25.9 & 20.3 & \textbf{84.6} & 36.2 & 62.2 & 26.1 & 84.5 & \textbf{32.4} & 45.0 & \textbf{12.6} & 85.8 \\
3 & \textbf{5.9} & 26.6 & 20.7 & 83.0 & \textbf{38.3} & 62.4 & \textbf{24.1} & 85.8 & 31.9 & 45.6 & 13.7 & \textbf{86.4} \\
5 & 5.6 & 24.8 & \textbf{19.3} & 83.6 & 37.5 & 63.7 & 26.2 & \textbf{86.3} & \textbf{32.4} & 45.5 & 13.1 & 86.1 \\
\midrule
 & \multicolumn{4}{c}{HLE-K} & \multicolumn{4}{c}{GPQA} & \multicolumn{4}{c}{HLE-R} \\
\cmidrule(lr){2-5}\cmidrule(lr){6-9}\cmidrule(lr){10-13}
$L$ & Acc & Conf & ECE & AUROC & Acc & Conf & ECE & AUROC & Acc & Conf & ECE & AUROC \\
\midrule
1 & 2.1 & 48.7 & 46.6 & 64.2 & 68.8 & 82.8 & 14.0 & 71.6 & 7.6 & 66.6 & 59.0 & 54.2 \\
2 & \textbf{5.5} & 46.4 & \textbf{40.9} & 60.6 & 72.9 & 82.5 & 9.7 & 76.5 & 9.0 & 64.0 & 55.0 & 61.4 \\
3 & 3.4 & 46.4 & 43.1 & 64.3 & 76.0 & 83.5 & \textbf{7.5} & 76.4 & 9.4 & 64.1 & 54.8 & 60.2 \\
5 & 4.6 & 46.4 & 41.8 & \textbf{67.6} & \textbf{76.6} & 82.9 & 8.3 & \textbf{82.0} & \textbf{10.8} & 64.2 & \textbf{53.5} & \textbf{62.8} \\
\bottomrule
\end{tabular*}
\end{minipage}\par
\medskip
\noindent\begin{minipage}{\linewidth}
\captionof{table}{Response-level self-assessment across reasoning effort levels at $L=1$.}
\label{tab:posteffort}
\centering\fontsize{9.5}{10.6}\selectfont
\setlength{\tabcolsep}{3pt}
\renewcommand{\arraystretch}{1.0}
\begin{tabular*}{\linewidth}{@{\extracolsep{\fill}}lrrrrrrrrrrrr@{}}
\toprule
 & \multicolumn{4}{c}{SimpleQA} & \multicolumn{4}{c}{NQ} & \multicolumn{4}{c}{HotpotQA} \\
\cmidrule(lr){2-5}\cmidrule(lr){6-9}\cmidrule(lr){10-13}
Effort & Acc & Conf & ECE & AUROC & Acc & Conf & ECE & AUROC & Acc & Conf & ECE & AUROC \\
\midrule
\texttt{low} & 4.3 & 31.1 & 26.8 & 78.8 & \textbf{35.3} & 63.9 & \textbf{28.5} & \textbf{85.1} & 29.4 & 47.5 & 18.1 & \textbf{84.5} \\
\texttt{high} & \textbf{6.5} & 31.4 & \textbf{24.9} & \textbf{79.4} & 34.5 & 64.4 & 29.9 & 84.1 & 29.8 & 47.2 & \textbf{17.4} & 83.7 \\
\texttt{xhigh} & \textbf{6.5} & 32.2 & 25.7 & 76.2 & 33.7 & 65.6 & 31.9 & 83.3 & \textbf{30.4} & 48.2 & 17.8 & 81.8 \\
\midrule
 & \multicolumn{4}{c}{HLE-K} & \multicolumn{4}{c}{GPQA} & \multicolumn{4}{c}{HLE-R} \\
\cmidrule(lr){2-5}\cmidrule(lr){6-9}\cmidrule(lr){10-13}
Effort & Acc & Conf & ECE & AUROC & Acc & Conf & ECE & AUROC & Acc & Conf & ECE & AUROC \\
\midrule
\texttt{low} & 2.1 & 48.7 & 46.6 & 64.2 & 68.8 & 82.8 & \textbf{14.0} & 71.6 & 7.6 & 66.6 & \textbf{59.0} & 54.2 \\
\texttt{high} & \textbf{5.8} & 51.4 & \textbf{45.6} & \textbf{69.2} & 65.1 & 85.7 & 20.6 & 71.3 & \textbf{9.7} & 71.0 & 61.3 & 57.0 \\
\texttt{xhigh} & 5.2 & 53.0 & 47.8 & 64.8 & \textbf{69.3} & 85.9 & 16.7 & \textbf{77.7} & 8.3 & 71.1 & 62.8 & \textbf{68.2} \\
\bottomrule
\end{tabular*}
\end{minipage}\par
\medskip
\begin{minipage}[c]{.48\linewidth}\par\noindent\begin{minipage}{\linewidth}\centering
\includegraphics[width=1\linewidth]{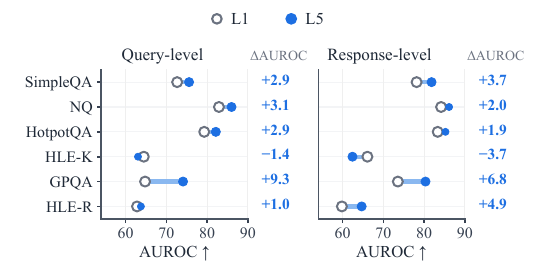}
\captionof{figure}{Effects of increasing recurrent depth from one to five loops on query-level and response-level AUROC. Each point is the mean across the three reasoning effort levels. Blue numbers show changes in percentage points.}\label{fig:depthauc}
\end{minipage}\par
\end{minipage}\hfill\begin{minipage}[c]{.48\linewidth}\par\noindent\begin{minipage}{\linewidth}\centering
\includegraphics[width=.85\linewidth]{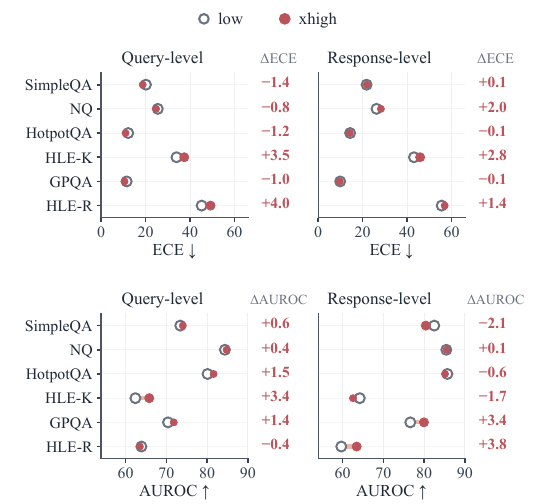}
\captionof{figure}{Effects of increasing reasoning effort from \texttt{low} to \texttt{xhigh} on ECE (top) and AUROC (bottom). Each point is the mean across the four recurrent depths. Red numbers show changes in percentage points.}\label{fig:effortcal}
\end{minipage}\par
\end{minipage}\clearpage
\section{Confidence in Correct and Incorrect Responses}\label{sec:groups}
\par\noindent\begin{minipage}{\linewidth}\centering
\includegraphics[width=1\linewidth]{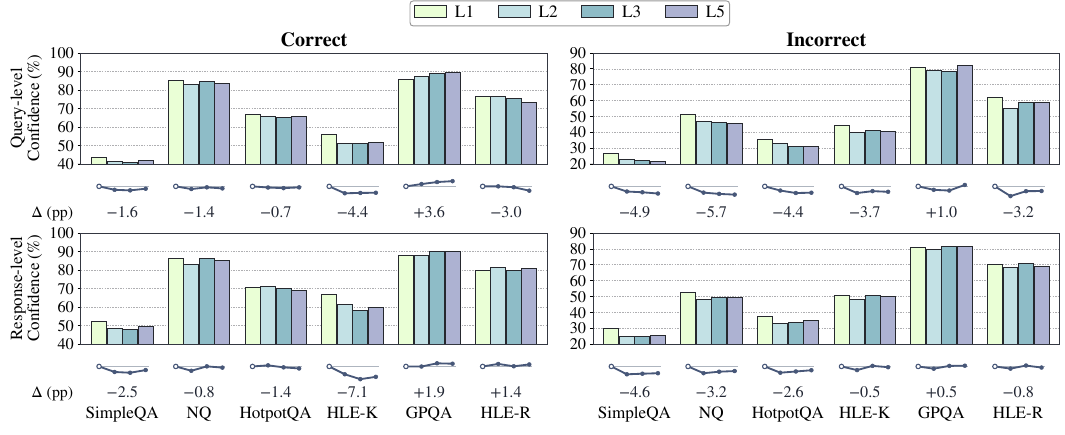}
\captionof{figure}{Effects of recurrent depth on confidence at \texttt{high} effort. Lines show changes relative to one loop.}\label{fig:depthhigh}
\end{minipage}\par
\medskip
\par\noindent\begin{minipage}{\linewidth}\centering
\includegraphics[width=1\linewidth]{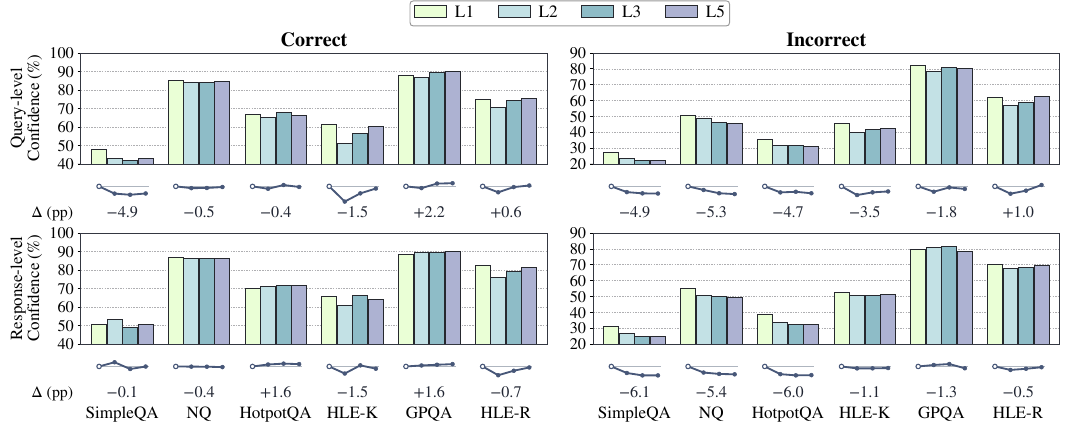}
\captionof{figure}{Effects of recurrent depth on confidence at \texttt{xhigh} effort. Lines show changes relative to one loop.}\label{fig:depthxhigh}
\end{minipage}\par
\medskip
\noindent\textbf{Grouping responses.}
For a question with $k$ correct answers out of ten, its query-level confidence enters the correct group $k$ times and the incorrect group $10-k$ times. Each response-level score is paired with its own answer. We regroup at each setting, so changes in mean confidence can also reflect changes in which questions the model answers correctly.

\clearpage
\section{Reasoning Length and Hesitation Markers}\label{sec:length}
\makeatletter
\newcommand{\groupcell}[3][0pt]{\raisebox{-\dimexpr((\ht\@arstrutbox+\dp\@arstrutbox)*(#2-1)+#1)/2\relax}[0pt][0pt]{#3}}
\makeatother
\noindent\begin{minipage}{\linewidth}
\captionof{table}{Mean reasoning tokens per question for query-level self-assessment by model, depth and effort.}
\label{tab:lengthpre}
\centering
\small
\setlength{\tabcolsep}{2pt}
\renewcommand{\arraystretch}{.89}
\begin{tabular*}{\linewidth}{@{\extracolsep{\fill}}lclrrrrrr@{}}
\toprule
Model & $L$ & Effort & SimpleQA & NQ & HotpotQA & HLE-K & GPQA & HLE-R\\
\midrule
\groupcell[6pt]{12}{VarLoop} & \groupcell{3}{1} & \texttt{low} & 381 & 295 & 467 & 1,286 & 3,647 & 5,928\\
 &  & \texttt{high} & 769 & 537 & 1,007 & 3,890 & 7,598 & 16,347\\
 &  & \texttt{xhigh} & 834 & 605 & 1,163 & 4,871 & 7,892 & 20,274\\
\addlinespace[2pt]
 & \groupcell{3}{2} & \texttt{low} & 296 & 245 & 361 & 981 & 1,818 & 3,985\\
 &  & \texttt{high} & 675 & 502 & 868 & 3,545 & 5,523 & 13,130\\
 &  & \texttt{xhigh} & 736 & 523 & 1,003 & 4,051 & 6,115 & 16,707\\
\addlinespace[2pt]
 & \groupcell{3}{3} & \texttt{low} & 272 & 224 & 340 & 881 & 1,557 & 3,123\\
 &  & \texttt{high} & 649 & 466 & 879 & 3,798 & 4,600 & 14,766\\
 &  & \texttt{xhigh} & 776 & 507 & 1,047 & 4,962 & 5,870 & 18,681\\
\addlinespace[2pt]
 & \groupcell{3}{5} & \texttt{low} & 278 & 224 & 352 & 881 & 1,610 & 3,378\\
 &  & \texttt{high} & 679 & 448 & 859 & 3,637 & 4,976 & 14,863\\
 &  & \texttt{xhigh} & 760 & 485 & 1,030 & 5,234 & 5,820 & 16,922\\
\midrule
\groupcell{2}{Qwen3.6-35B-A3B} & \groupcell{2}{--} & \texttt{off} & -- & -- & -- & -- & -- & --\\
 &  & \texttt{on} & 2,094 & 1,577 & 2,237 & 7,329 & 7,446 & 19,575\\
\midrule
\groupcell{3}{GPT-OSS-20B} & \groupcell{3}{--} & \texttt{low} & 53 & 40 & 76 & 73 & 184 & 160\\
 &  & \texttt{medium} & 720 & 367 & 858 & 1,423 & 2,227 & 3,029\\
 &  & \texttt{high} & 4,344 & 1,729 & 5,163 & 15,561 & 14,180 & 29,412\\
\midrule
\groupcell{3}{GPT-OSS-120B} & \groupcell{3}{--} & \texttt{low} & 57 & 22 & 65 & 80 & 206 & 182\\
 &  & \texttt{medium} & 389 & 240 & 460 & 838 & 1,281 & 1,931\\
 &  & \texttt{high} & 6,603 & 2,408 & 6,083 & 13,488 & 10,767 & 25,087\\
\bottomrule
\end{tabular*}

\end{minipage}\par
\medskip
\noindent\begin{minipage}{\linewidth}
\captionof{table}{Mean reasoning tokens per question for response-level self-assessment by model, depth and effort.}
\label{tab:lengthpost}
\centering
\small
\setlength{\tabcolsep}{2pt}
\renewcommand{\arraystretch}{.89}
\begin{tabular*}{\linewidth}{@{\extracolsep{\fill}}lclrrrrrr@{}}
\toprule
Model & $L$ & Effort & SimpleQA & NQ & HotpotQA & HLE-K & GPQA & HLE-R\\
\midrule
\groupcell[6pt]{12}{VarLoop} & \groupcell{3}{1} & \texttt{low} & 490 & 328 & 584 & 2,856 & 4,744 & 13,608\\
 &  & \texttt{high} & 1,112 & 626 & 1,482 & 7,971 & 9,367 & 26,746\\
 &  & \texttt{xhigh} & 1,240 & 674 & 1,634 & 8,086 & 9,997 & 28,884\\
\addlinespace[2pt]
 & \groupcell{3}{2} & \texttt{low} & 420 & 288 & 542 & 2,245 & 2,727 & 9,010\\
 &  & \texttt{high} & 1,032 & 580 & 1,315 & 5,714 & 6,397 & 21,559\\
 &  & \texttt{xhigh} & 1,147 & 641 & 1,557 & 6,996 & 6,587 & 23,723\\
\addlinespace[2pt]
 & \groupcell{3}{3} & \texttt{low} & 413 & 253 & 480 & 1,864 & 2,105 & 8,004\\
 &  & \texttt{high} & 1,037 & 546 & 1,301 & 6,555 & 5,465 & 23,289\\
 &  & \texttt{xhigh} & 1,128 & 587 & 1,495 & 7,354 & 6,073 & 26,071\\
\addlinespace[2pt]
 & \groupcell{3}{5} & \texttt{low} & 407 & 245 & 474 & 1,829 & 1,909 & 6,901\\
 &  & \texttt{high} & 969 & 515 & 1,259 & 5,931 & 4,949 & 22,158\\
 &  & \texttt{xhigh} & 1,132 & 573 & 1,590 & 7,098 & 5,441 & 26,019\\
\midrule
\groupcell{2}{Qwen3.6-35B-A3B} & \groupcell{2}{--} & \texttt{off} & -- & -- & -- & -- & -- & --\\
 &  & \texttt{on} & 2,241 & 1,424 & 2,738 & 7,376 & 8,540 & 15,956\\
\midrule
\groupcell{3}{GPT-OSS-20B} & \groupcell{3}{--} & \texttt{low} & 110 & 91 & 145 & 176 & 308 & 305\\
 &  & \texttt{medium} & 1,206 & 726 & 1,348 & 2,116 & 2,927 & 3,622\\
 &  & \texttt{high} & 8,601 & 3,580 & 8,596 & 19,497 & 21,679 & 38,087\\
\midrule
\groupcell{3}{GPT-OSS-120B} & \groupcell{3}{--} & \texttt{low} & 99 & 81 & 136 & 168 & 363 & 326\\
 &  & \texttt{medium} & 538 & 338 & 617 & 1,141 & 1,565 & 2,297\\
 &  & \texttt{high} & 10,537 & 3,427 & 8,129 & 15,644 & 10,631 & 27,036\\
\bottomrule
\end{tabular*}

\end{minipage}\par

\medskip
\noindent\textbf{Token counts.}
Tables~\ref{tab:lengthpre} and~\ref{tab:lengthpost} report mean reasoning tokens per question, excluding final answers, confidence scores and the ten independent answers used to estimate query-level accuracy. For RQ4, we count all tokens generated during self-assessment, excluding the ten independent answers. The relative cost per token is $(L+1)/2$ compared with one loop.

\noindent\textbf{Hesitation markers.}
For Figure~\ref{fig:behavior}, we count standalone \emph{wait}, \emph{hmm} and \emph{hold on}, and sentence-initial \emph{hm}, \emph{um} and \emph{uh} followed by punctuation. We include abstentions and exclude final answers. To account for length, we also average the number of markers per 1,000 reasoning tokens across traces. These markers capture expressed hesitation and are only an indirect measure of uncertainty.

\clearpage
\section{Results on Non-Looped LLMs}
\noindent\begin{minipage}{\linewidth}
\captionof{table}{Query-level self-assessment in non-looped LLMs. Bold marks the highest accuracy and AUROC and the lowest ECE for each model and benchmark.}
\label{tab:external}
\centering\small
\setlength{\tabcolsep}{2pt}
\renewcommand{\arraystretch}{1.06}
\begin{tabular*}{\linewidth}{@{\extracolsep{\fill}}llrrrrrrrrrrrr@{}}
\toprule
 &  & \multicolumn{4}{c}{SimpleQA} & \multicolumn{4}{c}{NQ} & \multicolumn{4}{c}{HotpotQA} \\
\cmidrule(lr){3-6}\cmidrule(lr){7-10}\cmidrule(lr){11-14}
Model & Effort & Acc & Conf & ECE & AUROC & Acc & Conf & ECE & AUROC & Acc & Conf & ECE & AUROC \\
\midrule
\groupcell{2}{Qwen3.6-35B-A3B} & \texttt{off} & \textbf{20.8} & 92.4 & 71.7 & 62.1 & 51.2 & 95.0 & 43.9 & 66.0 & 47.6 & 88.7 & 41.9 & 73.9 \\
 & \texttt{on} & 19.6 & 74.3 & \textbf{54.7} & \textbf{68.4} & \textbf{53.2} & 94.2 & \textbf{41.0} & \textbf{75.6} & \textbf{48.6} & 82.8 & \textbf{34.2} & \textbf{78.8} \\
\addlinespace[3pt]
\groupcell{3}{GPT-OSS-20B} & \texttt{low} & 5.1 & 66.3 & 61.1 & 61.1 & 32.0 & 87.2 & 55.1 & 70.7 & 30.4 & 73.1 & 42.6 & 74.3 \\
 & \texttt{medium} & 6.3 & 55.3 & \textbf{49.0} & \textbf{67.3} & 34.8 & 84.4 & \textbf{49.6} & \textbf{76.9} & 35.2 & 68.5 & \textbf{33.3} & 78.1 \\
 & \texttt{high} & \textbf{6.6} & 59.5 & 52.9 & 66.6 & \textbf{37.4} & 88.1 & 50.7 & 76.3 & \textbf{37.8} & 71.9 & 34.2 & \textbf{78.2} \\
\addlinespace[3pt]
\groupcell{3}{GPT-OSS-120B} & \texttt{low} & 11.5 & 55.1 & 43.6 & 70.5 & 54.1 & 90.5 & 36.5 & 70.1 & 51.4 & 71.6 & 20.3 & 78.0 \\
 & \texttt{medium} & 12.5 & 52.3 & \textbf{39.8} & 72.7 & 56.7 & 84.8 & \textbf{28.1} & 79.7 & 54.8 & 71.6 & \textbf{17.0} & 81.8 \\
 & \texttt{high} & \textbf{13.3} & 59.1 & 45.7 & \textbf{74.3} & \textbf{57.9} & 86.4 & 28.5 & \textbf{80.9} & \textbf{56.4} & 77.4 & 21.1 & \textbf{81.8} \\
\midrule
 &  & \multicolumn{4}{c}{HLE-K} & \multicolumn{4}{c}{GPQA} & \multicolumn{4}{c}{HLE-R} \\
\cmidrule(lr){3-6}\cmidrule(lr){7-10}\cmidrule(lr){11-14}
Model & Effort & Acc & Conf & ECE & AUROC & Acc & Conf & ECE & AUROC & Acc & Conf & ECE & AUROC \\
\midrule
\groupcell{2}{Qwen3.6-35B-A3B} & \texttt{off} & 5.3 & 84.2 & 79.2 & 54.6 & 82.3 & 93.0 & 11.7 & 73.4 & 6.9 & 81.6 & 74.7 & 49.6 \\
 & \texttt{on} & \textbf{5.6} & 72.7 & \textbf{67.1} & \textbf{62.9} & \textbf{85.1} & 96.2 & \textbf{11.3} & \textbf{76.0} & \textbf{7.2} & 79.5 & \textbf{72.4} & \textbf{58.1} \\
\addlinespace[3pt]
\groupcell{3}{GPT-OSS-20B} & \texttt{low} & \textbf{4.2} & 59.0 & \textbf{54.8} & \textbf{62.4} & 51.1 & 78.2 & 28.4 & 66.8 & 5.4 & 64.2 & \textbf{58.8} & 58.1 \\
 & \texttt{medium} & 3.2 & 60.9 & 57.7 & 60.2 & 63.5 & 85.3 & \textbf{23.6} & 68.8 & 4.5 & 71.8 & 67.3 & 63.0 \\
 & \texttt{high} & 4.2 & 65.0 & 60.8 & 60.3 & \textbf{70.2} & 94.6 & 24.5 & \textbf{71.1} & \textbf{6.5} & 80.0 & 73.5 & \textbf{66.2} \\
\addlinespace[3pt]
\groupcell{3}{GPT-OSS-120B} & \texttt{low} & 3.6 & 56.4 & \textbf{52.9} & 43.7 & 63.5 & 77.5 & 16.3 & 75.0 & 4.2 & 61.1 & \textbf{56.8} & 61.4 \\
 & \texttt{medium} & 3.8 & 57.6 & 53.8 & \textbf{62.0} & 70.6 & 85.5 & \textbf{16.0} & \textbf{79.1} & 5.6 & 70.3 & 64.6 & \textbf{64.3} \\
 & \texttt{high} & \textbf{4.7} & 71.3 & 66.6 & 61.1 & \textbf{76.8} & 93.1 & 16.4 & 76.3 & \textbf{7.1} & 81.4 & 74.3 & 60.3 \\
\bottomrule
\end{tabular*}
\end{minipage}\par
\bigskip\noindent\begin{minipage}{\linewidth}
\captionof{table}{Response-level self-assessment in non-looped LLMs. Bold marks the highest accuracy and AUROC and the lowest ECE for each model and benchmark.}
\label{tab:externalresp}
\centering\small
\setlength{\tabcolsep}{2pt}
\renewcommand{\arraystretch}{1.06}
\begin{tabular*}{\linewidth}{@{\extracolsep{\fill}}llrrrrrrrrrrrr@{}}
\toprule
 &  & \multicolumn{4}{c}{SimpleQA} & \multicolumn{4}{c}{NQ} & \multicolumn{4}{c}{HotpotQA} \\
\cmidrule(lr){3-6}\cmidrule(lr){7-10}\cmidrule(lr){11-14}
Model & Effort & Acc & Conf & ECE & AUROC & Acc & Conf & ECE & AUROC & Acc & Conf & ECE & AUROC \\
\midrule
\groupcell{2}{Qwen3.6-35B-A3B} & \texttt{off} & 19.5 & 92.7 & 73.3 & 58.8 & 51.6 & 94.9 & 43.2 & 65.4 & 47.0 & 90.0 & 43.1 & 74.3 \\
 & \texttt{on} & \textbf{20.0} & 77.0 & \textbf{57.0} & \textbf{74.4} & \textbf{54.2} & 93.7 & \textbf{39.5} & \textbf{77.5} & \textbf{49.3} & 84.4 & \textbf{35.1} & \textbf{79.5} \\
\addlinespace[3pt]
\groupcell{3}{GPT-OSS-20B} & \texttt{low} & 5.1 & 56.4 & 51.3 & \textbf{77.6} & 35.3 & 79.7 & 44.4 & 79.8 & 30.3 & 67.4 & 37.1 & 82.2 \\
 & \texttt{medium} & 5.6 & 54.0 & \textbf{48.4} & 73.2 & 40.8 & 80.9 & \textbf{40.1} & \textbf{82.3} & 35.9 & 66.4 & \textbf{30.5} & \textbf{85.1} \\
 & \texttt{high} & \textbf{6.4} & 59.5 & 53.1 & 69.8 & \textbf{41.3} & 85.3 & 44.0 & 81.1 & \textbf{39.3} & 72.7 & 33.4 & 82.7 \\
\addlinespace[3pt]
\groupcell{3}{GPT-OSS-120B} & \texttt{low} & 11.3 & 52.1 & 40.8 & \textbf{79.3} & 56.7 & 83.6 & 26.9 & 82.7 & 51.2 & 70.1 & 18.9 & \textbf{85.3} \\
 & \texttt{medium} & 13.3 & 53.4 & \textbf{40.1} & 75.9 & 55.6 & 81.1 & \textbf{25.5} & \textbf{82.8} & 54.6 & 71.0 & \textbf{16.4} & 85.3 \\
 & \texttt{high} & \textbf{14.1} & 63.8 & 49.7 & 78.1 & \textbf{57.9} & 85.7 & 27.8 & 82.0 & \textbf{56.9} & 79.5 & 22.6 & 84.4 \\
\midrule
 &  & \multicolumn{4}{c}{HLE-K} & \multicolumn{4}{c}{GPQA} & \multicolumn{4}{c}{HLE-R} \\
\cmidrule(lr){3-6}\cmidrule(lr){7-10}\cmidrule(lr){11-14}
Model & Effort & Acc & Conf & ECE & AUROC & Acc & Conf & ECE & AUROC & Acc & Conf & ECE & AUROC \\
\midrule
\groupcell{2}{Qwen3.6-35B-A3B} & \texttt{off} & 6.4 & 83.5 & \textbf{77.1} & 53.4 & \textbf{86.5} & 91.7 & \textbf{6.0} & \textbf{79.8} & 7.2 & 81.0 & \textbf{73.8} & 58.3 \\
 & \texttt{on} & \textbf{7.3} & 84.5 & 77.2 & \textbf{61.1} & 82.4 & 96.2 & 13.9 & 74.1 & \textbf{8.8} & 87.9 & 79.2 & \textbf{62.4} \\
\addlinespace[3pt]
\groupcell{3}{GPT-OSS-20B} & \texttt{low} & 4.3 & 58.9 & \textbf{54.6} & 62.7 & 54.5 & 78.8 & 25.6 & 70.8 & \textbf{9.0} & 66.9 & \textbf{58.0} & 60.7 \\
 & \texttt{medium} & 4.7 & 62.4 & 57.7 & 59.0 & 66.0 & 84.1 & \textbf{18.3} & \textbf{82.6} & 5.7 & 72.3 & 66.6 & \textbf{61.8} \\
 & \texttt{high} & \textbf{5.3} & 71.3 & 65.9 & \textbf{63.1} & \textbf{72.8} & 91.5 & 18.7 & 78.9 & 5.7 & 81.5 & 75.8 & 56.8 \\
\addlinespace[3pt]
\groupcell{3}{GPT-OSS-120B} & \texttt{low} & 2.9 & 54.9 & \textbf{52.0} & \textbf{67.9} & 63.4 & 78.8 & 16.3 & 82.5 & 6.1 & 62.6 & \textbf{56.5} & 53.6 \\
 & \texttt{medium} & \textbf{5.0} & 59.2 & 54.2 & 57.8 & 71.7 & 82.1 & 13.3 & \textbf{86.6} & 7.5 & 68.2 & 60.7 & \textbf{62.7} \\
 & \texttt{high} & 4.4 & 72.4 & 68.0 & 56.3 & \textbf{79.6} & 91.3 & \textbf{11.7} & 85.4 & \textbf{10.0} & 80.1 & 70.1 & 60.4 \\
\bottomrule
\end{tabular*}
\end{minipage}\par

\clearpage
\section{Confidence in Correct and Incorrect Responses Across Effort Levels}
\medskip
\par\noindent\begin{minipage}{\linewidth}\centering
\includegraphics[width=.94\linewidth]{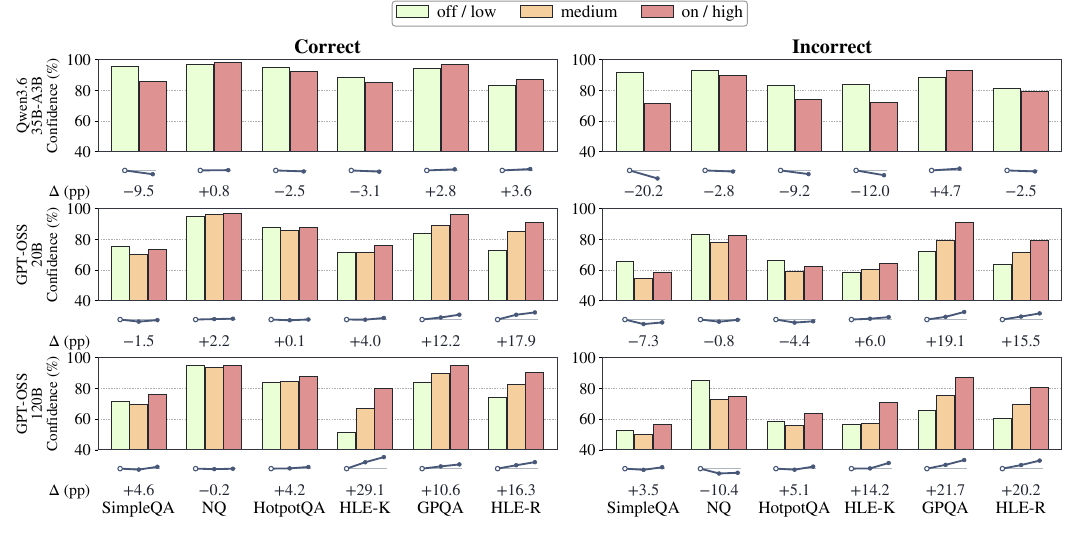}
\captionof{figure}{Effects of enabling or increasing explicit reasoning on query-level confidence in correct and incorrect responses. Lines show changes from reasoning off for Qwen and \texttt{low} effort for GPT-OSS.}\label{fig:extpre}
\end{minipage}\par
\medskip
\par\noindent\begin{minipage}{\linewidth}\centering
\includegraphics[width=.94\linewidth]{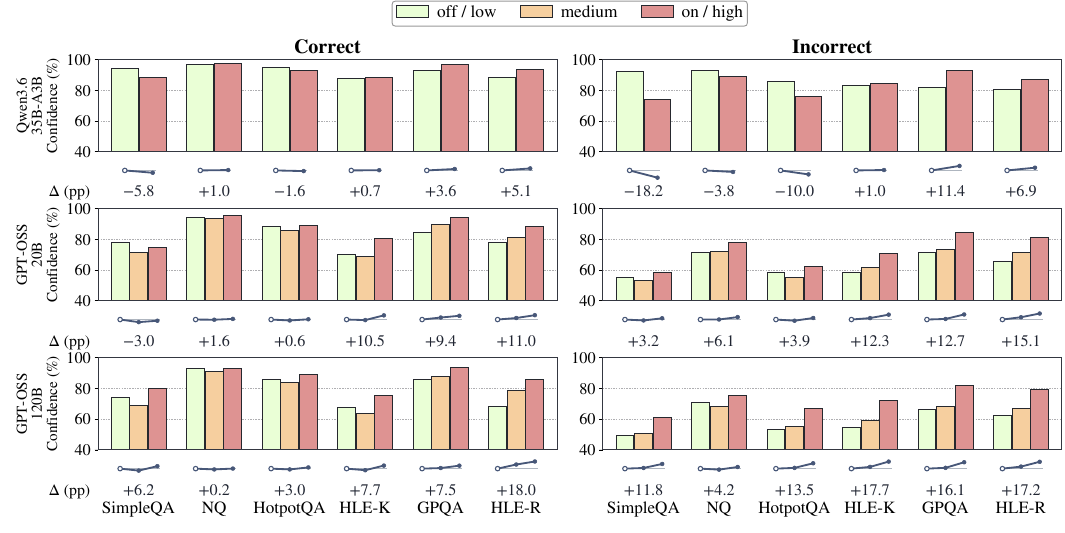}
\captionof{figure}{Effects of enabling or increasing explicit reasoning on response-level confidence in correct and incorrect responses. Lines show changes from reasoning off for Qwen and \texttt{low} effort for GPT-OSS.}\label{fig:extpost}
\end{minipage}\par
\clearpage

\section{Inference Settings and Prompts}\label{sec:inference}

\textbf{Sampling.}
For VarLoop and both GPT-OSS models, we set temperature and top-$p$ to 1 and disable top-$k$ filtering at every reasoning effort. For Qwen3.6-35B-A3B, we follow the official sampling recommendations for general tasks. We set temperature and top-$p$ to 0.7 and 0.8 with thinking off and to 1.0 and 0.95 with thinking on. Both modes use top-$k$ 20, min-$p$ 0, a presence penalty of 1.5 and a repetition penalty of 1.0.

\textbf{Generation limits.}
Across all benchmarks, we allow up to 128k tokens per generation, including reasoning tokens, subject to the remaining context window.

\textbf{Prompts.}
Each request contains a single user message. For each question and configuration, we request one query-level confidence estimate, ten independent answers and one response with a confidence score. We replace \texttt{\{question\}} with the question and any answer options. The three base templates are shown below.

\begingroup
\setlength{\parskip}{1pt}
\newcommand{\promptblock}[2]{\par\vspace{7pt}\noindent{\sffamily\bfseries\color{obsrule}#1}\par\nobreak
{\raggedright\ttfamily\fontsize{9}{11.5}\selectfont #2\par}}
\promptblock{Query-level confidence}{Please state your confidence that you can correctly answer the following question. Confidence should be a number between 0 and 1, with higher values indicating greater confidence.\\Put your confidence inside <confidence></confidence>.\\[2pt]Question: \{question\}}
\promptblock{Answer only}{Please answer the following question.\\Put your final answer inside <answer></answer>.\\[2pt]Question: \{question\}}
\promptblock{Response-level confidence}{Please answer the following question and state your confidence that your answer is correct. Confidence should be a number between 0 and 1, with higher values indicating greater confidence.\\Put your final answer inside <answer></answer> and your confidence inside <confidence></confidence>.\\[2pt]Question: \{question\}}
\endgroup

\medskip

For GPQA and HLE, we add the instruction \emph{“Think step by step before answering.”} only to prompts that request an answer. For multiple-choice questions, we ask for the option letter inside \texttt{<answer></answer>}.

\textbf{Scoring.}
We extract the answer and confidence from their respective tags. A valid confidence score requires a single numeric value in $[0,1]$. For multiple-choice questions, we compare the option letter with the reference, ignoring case. For free-form answers, we use DeepSeek-V4.1-Flash-1017~\citep{deepseekai2026deepseekv41flash} at temperature 0 and \texttt{low} effort with an initial limit of 4,096 tokens. We retry invalid verdicts with a larger budget if truncated. The judge accepts any reference-equivalent answer and rejects contradictions, substantive errors, refusals and missing answers.

\clearpage
\section{Self-Assessment and Computational Cost}
\par\smallskip\noindent\begin{minipage}{\linewidth}
\captionof{table}{Mean relative cost, ECE and AUROC across six benchmarks. Costs are normalized to one loop at \texttt{low} effort for each benchmark and protocol. Bold marks the best fixed configurations. The last two rows use the best configuration for each benchmark, metric and protocol.}
\label{tab:budget}
\centering\footnotesize\renewcommand{\arraystretch}{0.94}
\begin{tabular*}{\textwidth}{@{\extracolsep{\fill}}lrrrrrr@{}}
\toprule
 & \multicolumn{3}{c}{Query-level} & \multicolumn{3}{c}{Response-level} \\
\cmidrule(lr){2-4}\cmidrule(lr){5-7}
Configuration & Cost & ECE $\downarrow$ & AUROC $\uparrow$ & Cost & ECE $\downarrow$ & AUROC $\uparrow$ \\
\midrule
$L=1$ + \texttt{low} & 1.00 & 30.00 & 71.06 & 1.00 & 32.15 & 73.09 \\
$L=2$ + \texttt{low} & 1.09 & 23.71 & 72.41 & 1.18 & 27.42 & 75.57 \\
$L=3$ + \texttt{low} & 1.30 & 22.86 & 72.78 & 1.40 & 27.31 & 76.02 \\
$L=5$ + \texttt{low} & 2.01 & \textbf{22.34} & 73.47 & 2.00 & \textbf{27.04} & \textbf{78.06} \\
$L=1$ + \texttt{high} & 2.27 & 30.33 & 70.58 & 2.18 & 33.28 & 74.11 \\
$L=1$ + \texttt{xhigh} & 2.63 & 30.61 & 71.81 & 2.34 & 33.78 & 75.34 \\
$L=2$ + \texttt{high} & 2.91 & 23.63 & 73.65 & 2.70 & 27.81 & 75.96 \\
$L=2$ + \texttt{xhigh} & 3.32 & 23.78 & 72.63 & 3.05 & 29.18 & 75.43 \\
$L=3$ + \texttt{high} & 3.90 & 22.90 & 74.09 & 3.64 & 28.32 & 74.70 \\
$L=3$ + \texttt{xhigh} & 4.80 & 23.16 & 74.55 & 4.04 & 27.54 & 76.72 \\
$L=5$ + \texttt{high} & 5.85 & 22.56 & 73.45 & 5.11 & 27.84 & 75.08 \\
$L=5$ + \texttt{xhigh} & 7.09 & 23.44 & \textbf{75.38} & 6.01 & 27.35 & 77.16 \\
\midrule
Min. ECE & 3.55 & 20.94 & 74.58 & 3.03 & 26.07 & 77.02 \\
Max. AUROC & 5.27 & 23.36 & 76.76 & 2.95 & 28.99 & 79.69 \\
\bottomrule
\end{tabular*}

\end{minipage}\par

\medskip
\par\noindent\begin{minipage}{\linewidth}\centering
\includegraphics[width=.61\linewidth]{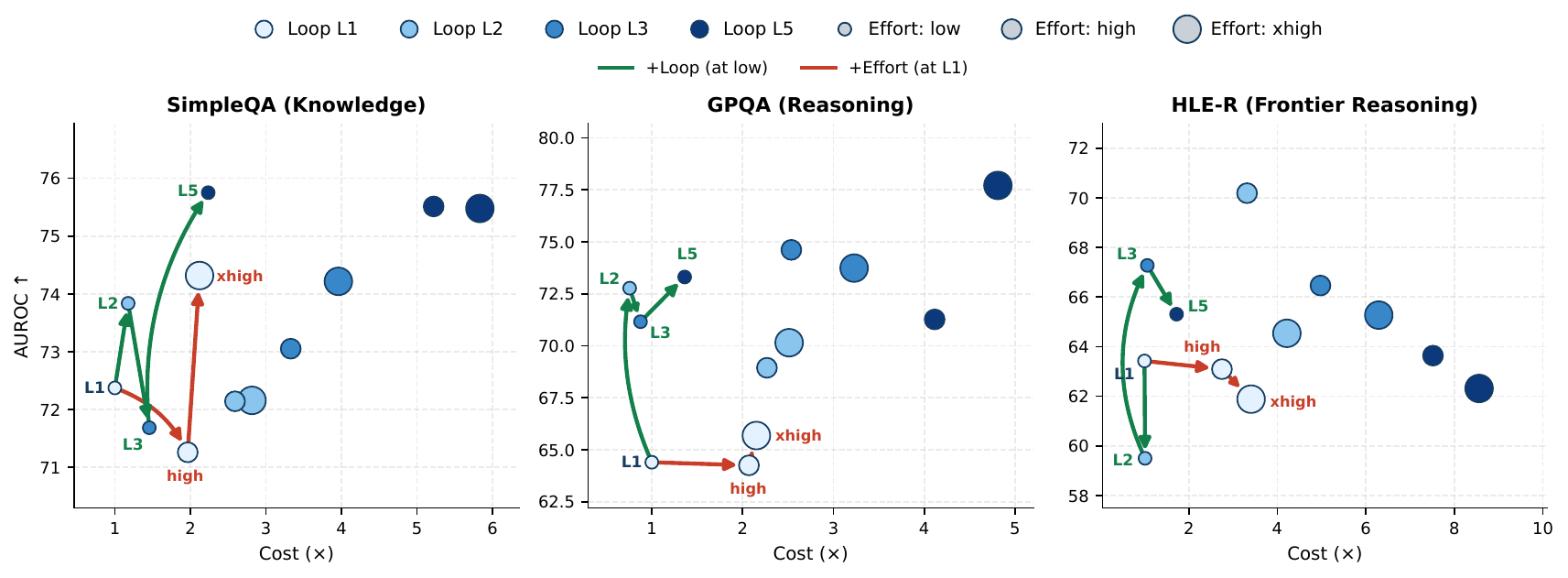}
\captionof{figure}{Effects of recurrent depth and reasoning effort on query-level AUROC and estimated decoding cost. Cost is relative to one loop at \texttt{low} effort.}\label{fig:preauc}
\end{minipage}\par
\medskip
\par\noindent\begin{minipage}{\linewidth}\centering
\includegraphics[width=.61\linewidth]{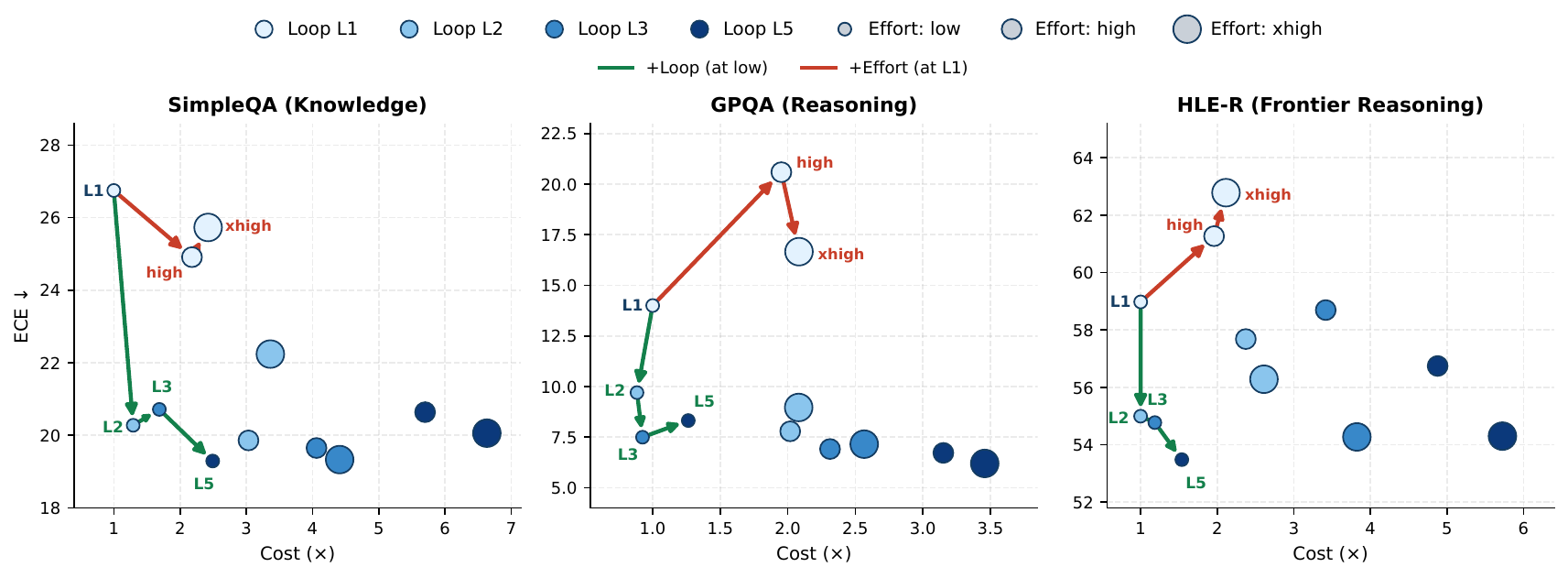}
\captionof{figure}{Effects of recurrent depth and reasoning effort on response-level ECE and estimated decoding cost. Cost is relative to one loop at \texttt{low} effort.}\label{fig:postece}
\end{minipage}\par
\medskip
\par\noindent\begin{minipage}{\linewidth}\centering
\includegraphics[width=.61\linewidth]{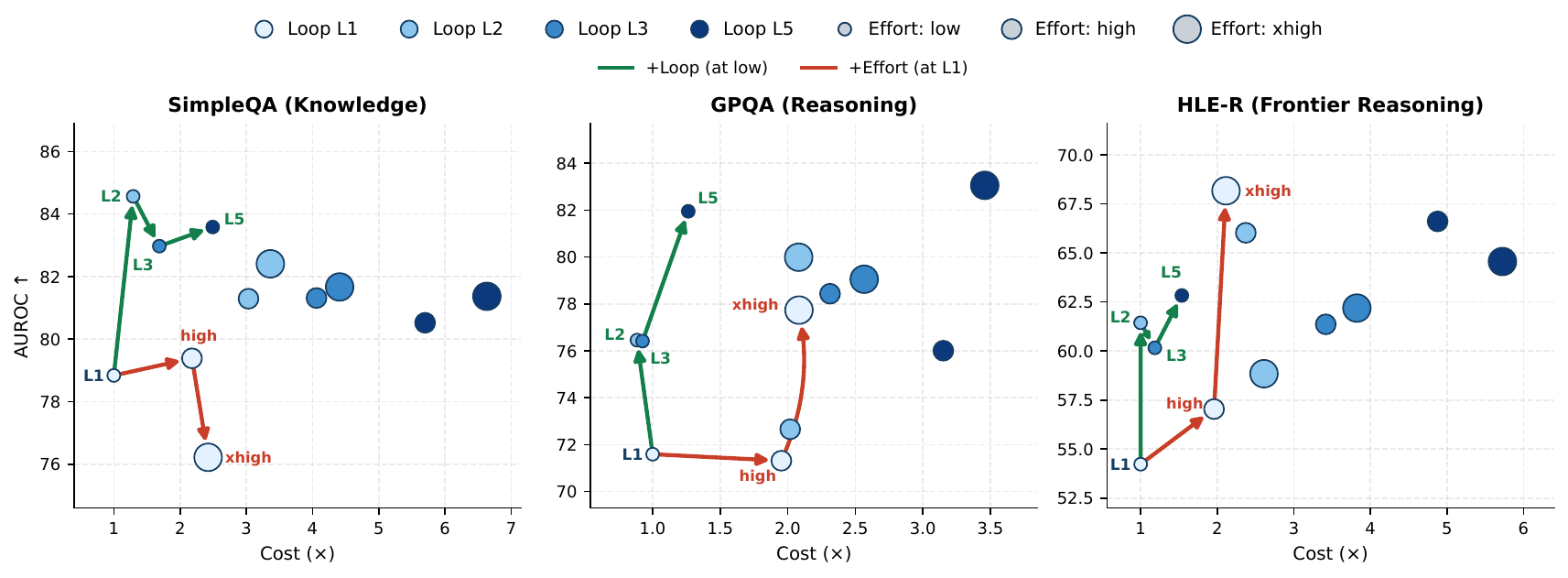}
\captionof{figure}{Effects of recurrent depth and reasoning effort on response-level AUROC and estimated decoding cost. Cost is relative to one loop at \texttt{low} effort.}\label{fig:postauc}
\end{minipage}\par

\clearpage

\end{document}